\pdfoutput=1
\documentclass[10pt,twocolumn,letterpaper]{article}

\usepackage[pagenumbers]{cvpr}

\usepackage{cuted}

\usepackage{currfile}

\usepackage{caption}
\usepackage{colortbl}
\usepackage{tabularx}
\usepackage[scaled=0.9]{couriers}

\usepackage{pgfplots}
\pgfplotsset{compat=1.18}

\usepackage{xspace}
\newcommand{\ourmodel}{PLAMI\xspace}

\definecolor{cvprblue}{rgb}{0.21,0.49,0.74}
\usepackage[pagebackref,breaklinks,colorlinks,allcolors=cvprblue]{hyperref}
\usepackage{xurl}
\IfFileExists{latexml.sty}{\usepackage{latexml}}{\newif\iflatexml\latexmlfalse}
\iflatexml\newcommand{\projectlink}{}\else\newcommand{\projectlink}{\\[4pt]{\small\url{https://www.di.ens.fr/willow/research/plami/}}}\fi

\def\confName{CVPR}
\def\confYear{2027}

\title{
\ourmodel: Efficient Robot Agents for Long-Horizon Manipulation
}

\author{
Sara Pieri$^{1}$ \quad Paul Pacaud$^{1}$ \quad Josef Sivic$^{2}$ \quad Shizhe Chen$^{1}$ \quad Cordelia Schmid$^{1}$\\[4pt]
$^{1}$Inria, \'Ecole normale sup\'erieure, CNRS, PSL Research University\\
$^{2}$Czech Institute of Informatics, Robotics and Cybernetics, Czech Technical University in Prague\projectlink
}

\newcommand{\maketitleappendix}{\twocolumn[\centering\Large\textbf{\thetitle}\\\vspace{0.5em}Appendix\\\vspace{1.0em}]}

\begin{document}
\twocolumn[{%
\renewcommand\twocolumn[1][]{#1}%
\maketitle
\iflatexml\begin{center}\url{https://www.di.ens.fr/willow/research/plami/}\end{center}\fi
\centering
\includegraphics[width=\linewidth]{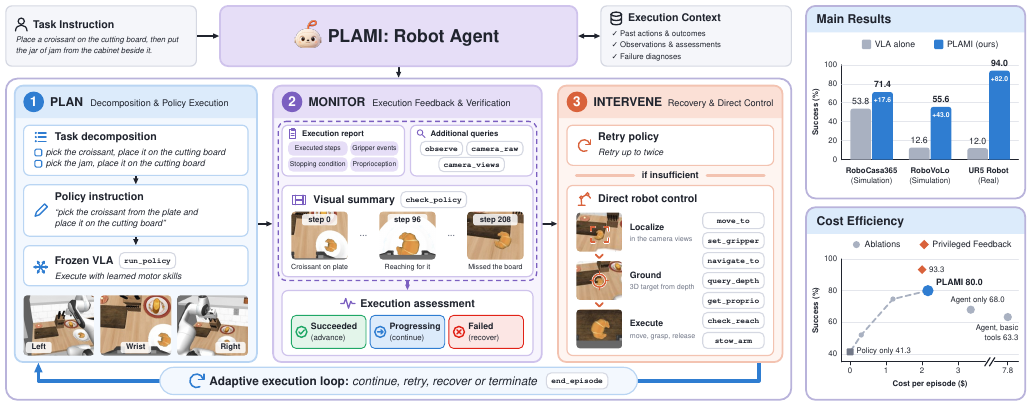}
\captionsetup{hypcap=false}
\captionof{figure}{\textbf{Overview of \ourmodel.}
Our vision-language agent plans subtasks for a frozen VLA, monitors execution through structured reports and compact visual summaries, and selectively intervenes through policy retries or sensor-grounded direct control.
All decisions rely on robot-accessible information, without privileged feedback.
\textbf{Right:} \ourmodel achieves higher success at lower inference cost than agent-only execution and substantially improves upon frozen VLAs across RoboCasa365~\cite{nasiriany2026robocasa365}, RoboVoLo~\cite{chen2026volo}, and real-world manipulation tasks.}
\captionsetup{hypcap=true}
\label{fig:teaser}%
\vspace{1em}
}]

\begin{abstract}
Vision-language-action models (VLAs) provide efficient action execution but remain limited in long-horizon reasoning and failure recovery. General-purpose agents offer complementary reasoning and adaptation capabilities, yet direct robot control incurs substantial inference overhead. Combining these approaches requires an effective interface for coordinating execution, feedback, and recovery.
We introduce \textbf{\ourmodel}, an agentic framework that \textbf{PLA}ns, \textbf{M}onitors, and \textbf{I}ntervenes with a frozen VLA policy. It delegates subtasks to the policy and constructs structured execution reports and compact visual summaries to assess progress and diagnose failures.
When execution fails, the agent decides whether to retry the policy or make targeted corrections through direct control. This enables our approach to exploit efficient learned motor skills while selectively engaging more costly agent-driven manipulation.
All decisions rely solely on robot-accessible information, without privileged environment state or task success signals.
We evaluate \ourmodel on RoboCasa365, RoboVoLo, and a real UR5 robot. 
Our approach achieves state-of-the-art performance, with particularly strong gains on long-horizon tasks.
On RoboCasa365, \ourmodel improves task success by 16.7 points while reducing inference cost by a factor of 3.6 compared with an agent using basic observation and control tools. 
Extensive ablations demonstrate the benefits of execution feedback for monitoring and selective intervention.
\end{abstract}

\section{Introduction}
\label{sec:intro}

Vision-language-action models (VLAs) have made substantial progress towards generalist robotic manipulation through large-scale training~\cite{brohan2023rt2,kim2024openvla,physicalintelligence2025pi05,team2026xiaomi}.
However, long-horizon, compositional, or reasoning-intensive tasks remain challenging.
Despite extensive data collection~\cite{o2024open}, current robot datasets still cover only a limited range of task compositions, and existing VLAs perform substantially worse on unseen task combinations than on familiar short-horizon tasks~\cite{nasiriany2026robocasa365,chen2026volo}.
Addressing these limitations requires reasoning about task structure, tracking the effects of actions, and adapting execution to recover from failures. In contrast, general-purpose agents powered by foundation models~\cite{comanici2025gemini,anthropic2026claude,achiam2023gpt} offer strong capabilities in reasoning, planning, and tool use.
Recent work shows that these agents can also control robots by writing programs with motion tools~\cite{liang2023code,chu2026openrua} or directly generating low-level action commands~\cite{chen2026show,jedlicki2026can}.
Yet, direct agent control introduces substantial reasoning and interaction overhead, while precise physical execution remains difficult~\cite{sharma2026roboarcade}.
VLAs and agents thus offer complementary capabilities: learned policies provide efficient and precise action execution on in-domain tasks, while agents support complex instruction understanding, progress estimation, and flexible adaptation to unfamiliar situations.

Recent frameworks exploit this complementarity by leveraging learned policies as callable tools within an agentic harness~\cite{chen2026volo,zhang2026harness}.
However, effective coordination requires more than task decomposition and policy invocation.
The agent must decide when to continue execution, when a subtask is complete, and when to take over from the policy.
Frequent observation and reasoning calls increase latency and cost, whereas sparse feedback can conceal failures or lead to premature transitions.
Moreover, some existing systems rely on privileged environment state or task success signals~\cite{zhang2026harness}, which are unavailable in real-world deployment.
This motivates our central question: \emph{How can a general-purpose agent coordinate with a frozen VLA policy to improve task success while minimizing inference overhead, without privileged information?}

To this end, we introduce \textbf{\ourmodel}, a closed-loop agentic framework that \textbf{PLA}ns task execution, \textbf{M}onitors progress, and \textbf{I}ntervenes when the policy cannot complete a subtask on its own (\cref{fig:teaser}).
\ourmodel uses a task-agnostic harness combining a frozen VLA with robot-accessible perception and direct control tools.
The agent decomposes instructions and delegates subtasks to the policy through execution calls with flexible budgets.
To support efficient monitoring, our interface constructs structured execution reports and compact visual summaries of policy execution.
Based on this evidence, the agent decides whether to continue policy execution, advance to the next subtask, or attempt recovery.
When policy retries are insufficient, the agent makes targeted corrections through direct control, grounding action targets in 3D space.
This adaptive coordination exploits efficient learned motor skills while selectively engaging more costly agent-driven manipulation.
All decisions, including episode termination, rely solely on robot-accessible information without privileged feedback.

We evaluate \ourmodel on RoboCasa365~\cite{nasiriany2026robocasa365}, RoboVoLo~\cite{chen2026volo}, and a real UR5 robot, examining both task performance and execution efficiency.
On the 50 RoboCasa365 target tasks, our approach improves the underlying VLA policy from 53.8\% to 71.4\% overall success, more than doubling success on unseen composite tasks.
On RoboVoLo, it increases overall success from 12.6\% to 55.6\%, outperforming VoLoAgent by 13.8 percentage points.
On the physical robot, \ourmodel achieves 94.0\% success across five tasks, compared with 12.0\% for the policy alone, and succeeds in 80.0\% of trials on the unseen task.
Our ablations on RoboCasa365 show that combining agentic reasoning with learned motor skills improves task success while reducing inference cost by 35\% compared with agent-only execution using our proposed perception and control tools.
Compared with an agent restricted to basic observation and motion commands, our approach achieves higher success at 3.6$\times$ lower inference cost.

\noindent Our contributions are summarized as follows:
\begin{itemize}
\item We introduce \ourmodel, a closed-loop agentic framework that integrates planning, monitoring, and intervention with a frozen VLA for long-horizon robotic manipulation, using only robot-accessible information.

\item We design an execution interface supporting flexible policy invocation, structured execution reports, compact visual summaries, and targeted sensor-grounded recovery.

\item Through simulation and real-world experiments, we demonstrate how learned policy execution and agent-driven control complement each other to improve task success and inference efficiency.

\end{itemize}

\section{Related Work}
\label{sec:related_work}

\begin{figure*}[t]
  \centering
  \includegraphics[width=\linewidth]{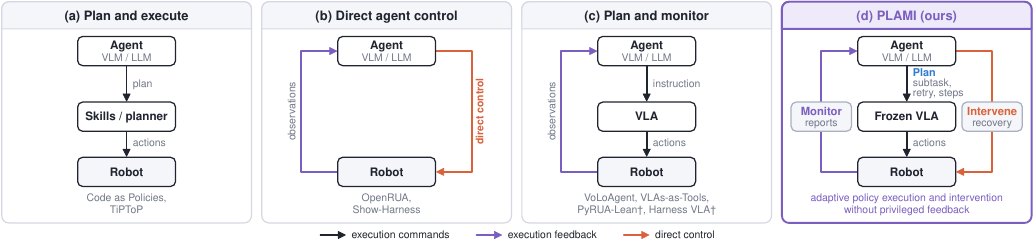}
\caption{\textbf{Agentic approaches to robotic manipulation.}
(a) The agent plans execution through predefined skills or motion planners.
(b) The agent directly controls the robot without a learned policy.
(c) The agent instructs a VLA and monitors execution through observations.
(d) \ourmodel integrates subtask planning, structured execution feedback with visual summaries, and selective direct intervention with a frozen VLA, without privileged feedback.
$^\dagger$Uses direct control and the simulator's success signal at test time.}
  \label{fig:families}
\end{figure*}

\noindent\textbf{Vision-Language Robotic Manipulation.}
Recent vision-language-action (VLA) models~\cite{kim2024openvla,physicalintelligence2025pi05,team2026xiaomi} and world-action models (WAMs)~\cite{ye2026dreamzero, kim2026cosmos} have demonstrated promising capabilities in robotic manipulation, benefiting from pretraining on large-scale Internet data~\cite{radford2021clip,grauman2022ego4d} and robot demonstrations~\cite{o2024open, khazatsky2024droid}.
However, collecting diverse robot interaction data remains costly and difficult to scale.
As a result, while these models can execute learned atomic manipulation skills well, they often struggle with task-level reasoning, long-horizon planning, and generalization to novel compositions of skills~\cite{nasiriany2026robocasa365,chen2026volo}.
This motivates combining the motor control capabilities of pretrained VLAs with the reasoning and planning capabilities of general-purpose foundation models~\cite{achiam2023gpt,anthropic2026claude,comanici2025gemini}.
In this work, we leverage pretrained VLA policies as tools within an agentic framework that plans, monitors, and intervenes for long-horizon robotic manipulation. 

\noindent\textbf{LLM/VLM-Based Robot Agents.}
Early works leverage the reasoning and planning capabilities of LLMs and VLMs to decompose complex instructions and invoke predefined perception and control APIs for robotic manipulation, such as SayCan~\cite{ahn2022saycan}, Code as Policies~\cite{liang2023code}, VoxPoser~\cite{huang2023voxposer}, and Inner Monologue~\cite{huang2023innermonologue}.
However, these works are limited by a fixed set of control APIs. Other approaches, such as TiPToP~\cite{shen2026tiptop}, combine foundation models with task and motion planning.
More recently, robot-use agents such as OpenRUA~\cite{chu2026openrua}, CaP-X~\cite{fu2026capx}, RAX~\cite{huang2026scaling}, and ASPIRE~\cite{lu2026aspire} employ general-purpose coding agents to autonomously develop perception, planning, and control programs, with some further leveraging online exploration to acquire and refine reusable skills.
Other approaches, such as Show-Harness~\cite{chen2026show}, enable general foundation models to directly drive physical execution.
While these methods demonstrate the potential of general-purpose foundation models for robotic manipulation, direct agent-driven control can incur substantial inference and exploration costs.
In contrast, our work leverages the motor control capabilities of pretrained VLAs, enabling the agent to focus on high-level planning, execution monitoring, and targeted intervention for efficient task execution.

\noindent\textbf{Agentic VLA Harnesses.}
Recent works integrate high-level VLM agents with pretrained VLA policies to enable long-horizon manipulation.
Harness VLA~\cite{zhang2026harness} combines frozen VLAs with analytic control primitives and memory-guided planning to extend their capabilities beyond the training distribution.
VoLoAgent~\cite{chen2026volo} introduces physical orchestration, allowing agents to monitor, interrupt, and redirect VLA execution through tool calls.
VLAs-as-Tools~\cite{lei2026towards} develops specialized VLA tools with execution feedback for event-triggered replanning.
SERA~\cite{du2026sera} and AdaHVLA~\cite{tang2026adahvla} further improve agent orchestration by adapting harnesses based on execution experience.
A systematic study~\cite{hu2026matters} investigates key design choices in hierarchical VLA systems, including planning, observation representations, memory, and skill termination.
While these approaches demonstrate the benefits of agentic orchestration, efficient coordination between learned policy execution and direct agent control under strictly unprivileged conditions remains less explored.
\ourmodel addresses this setting through a unified framework (\cref{fig:families}) that integrates subtask planning, structured execution monitoring, and selective intervention using only robot-accessible observations and control interfaces.

\section{Method}
\label{sec:method}

\subsection{Overall Framework}
\label{sec:framework}

\begin{figure*}[t]
  \centering
  \includegraphics[width=\linewidth]{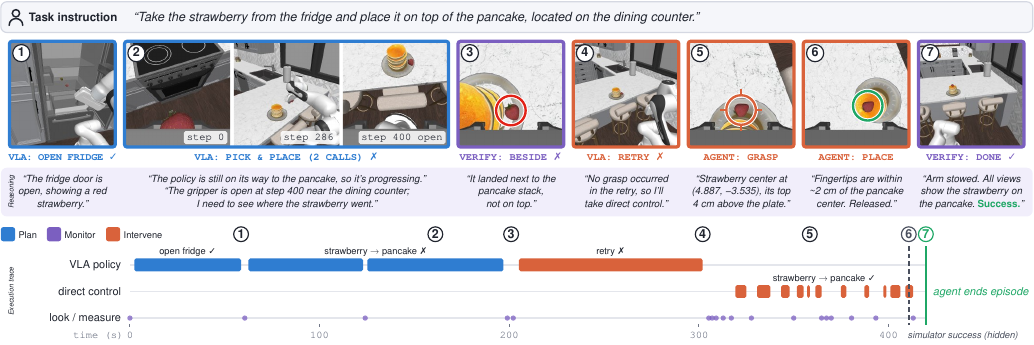}
    \caption{\textbf{Example execution of \ourmodel on a composite RoboCasa365 task.} After the policy misplaces the strawberry and a retry fails, the agent completes the placement through direct control. Italic text shows the agent's reasoning. The timeline shows policy calls, direct control, and observations, with the simulator's success signal (dashed, \emph{hidden from the agent}) and the agent's termination (green).}
  \label{fig:method}
\end{figure*}

We present \textbf{\ourmodel}, an agentic framework that uses a frozen VLA policy as a tool for efficient long-horizon robotic manipulation.
The agent \textbf{PLA}ns task execution, \textbf{M}onitors progress, and \textbf{I}ntervenes when the policy cannot complete a subtask on its own.
Our approach combines efficient VLA execution with flexible but costly agent reasoning, selectively engaging the agent to address the policy's limitations in generalization and failure recovery.
All execution decisions rely exclusively on robot-accessible information, including camera observations, proprioception, and embodiment specifications.
Neither the agent nor the policy receives privileged environment information or external task success signals.

\ourmodel operates in a closed loop, illustrated in \cref{fig:method}.
The agent selects a subtask and delegates its execution to the VLA (\cref{sec:plan}), then assesses the outcome using execution feedback (\cref{sec:monitor}).
It can continue policy execution, advance to the next subtask, or attempt recovery through policy retries and direct control (\cref{sec:intervene}).
The agent uses its interaction history to guide subsequent decisions and adapt its plan as execution unfolds.
For longer episodes, it compacts this history into concise summaries retaining relevant scene information, task progress, and failure diagnoses.
A unified tool interface (\cref{fig:teaser}) supports this loop through policy invocation, execution inspection, perception, and direct control.
Tool descriptions are instantiated from robot and policy specifications, exposing the available cameras, control capabilities, and execution limits (see Appendix~\ref{sec:supp-framework}).

\subsection{Plan: Task Planning and Policy Execution}
\label{sec:plan}

\noindent\textbf{Task decomposition.}
Given a natural language instruction, multi-view RGB-D observations, and embodiment specifications, the agent determines how to accomplish the task within the robot's physical capabilities.
The embodiment specifications describe the workspace, kinematic limits, gripper capabilities, and camera configuration.
The agent decomposes the task into an ordered sequence of subtasks, each corresponding to a manipulation objective involving an object or fixture, such as picking and placing an object, opening a door, or pressing a button.
It then formulates an instruction and a step budget for the selected subtask.

\noindent\textbf{Policy execution.}
The agent delegates execution through \texttt{run\_policy(instruction, steps)}.
The frozen VLA receives its original observations and robot state and generates action chunks until the execution budget is exhausted or no motion is detected over consecutive chunks.
The call then returns control to the agent, together with execution feedback and observations for outcome assessment.

\subsection{Monitor: Execution Feedback and Assessment}
\label{sec:monitor}

\noindent\textbf{Execution feedback with visual summary.}
We construct a structured report for each policy call, including execution steps, stopping conditions, gripper events (\eg, grasp, release, or slip), proprioception, and camera observations.
Gripper events are identified using predefined rules and recorded with timestamps and gripper-width measurements, together with sensor readings indicating contact or joint limits.
Since final observations alone may not reveal how an action unfolds or where it fails~\cite{duan2025aha,pacaud2027guardian}, we build a \emph{compact visual summary} through \texttt{check\_policy}.
The tool assembles recorded keyframes into a low-resolution image grid, with rows corresponding to cameras and columns to execution steps in chronological order.
It combines initial and final observations, gripper-event frames, and evenly sampled intermediate frames, with step and event annotations linking the visual evidence to the robot states.
The agent can request 6--12 columns, with eight by default, to adjust temporal detail.
This summary supports efficient assessment of progress and failure causes without inspecting the full video or frame-by-frame.
When the evidence is insufficient, the agent can selectively request additional camera observations, higher-resolution images, or metric 3D geometry derived from calibrated depth sensing.

\noindent\textbf{Execution assessment.}
The agent combines the execution report and visual evidence to determine whether the subtask has \emph{succeeded}, is \emph{progressing}, or has \emph{failed}.
It then advances to the next subtask, continues policy execution, or initiates intervention (\cref{sec:intervene}), respectively.
Once the agent determines that the overall task is complete, it calls \texttt{end\_episode}.
This decision relies only on the agent's own observations. Some agentic methods instead expose the simulator's success predicate to the agent during an episode~\cite{zhang2026harness,si2026fewer}, allowing it to explicitly optimize for this signal and continue execution until the predicate is satisfied. We exclude such privileged feedback, as it is unavailable in real-world deployment, and investigate its impact on task performance in \cref{sec:ablations}.

\subsection{Intervene: Recovery and Direct Control}
\label{sec:intervene}

\noindent\textbf{Policy retries.}
When the agent judges a policy attempt to have failed, it first retries the VLA up to two additional times.
If the policy remains unsuccessful, the agent can switch to direct control to restore conditions for policy execution or complete the subtask directly.

\noindent\textbf{Direct intervention.}
The agent uses \texttt{move\_to} to command absolute end-effector poses, \texttt{set\_gripper} to control the gripper openness, and \texttt{navigate\_to} to reposition a mobile base when available.
To determine motion targets, it can obtain world-frame point coordinates from posed depth images through \texttt{query\_depth}, together with the robot state through \texttt{get\_proprio}.
The agent is instructed to ground target coordinates in these measurements rather than estimating them directly from images.
It can also query kinematic reachability through \texttt{check\_reach} and move the arm to predefined configurations through \texttt{stow\_arm}.
Motion tools report whether a target is reached or execution is limited by contact or joint limits, providing feedback for the agent to diagnose failures and adjust subsequent actions.
The agent summarizes what it did during the intervention and monitors its progress to decide the next steps (\cref{sec:monitor}).

\section{Experiments}
\label{sec:experiments}
We evaluate \ourmodel on two simulation benchmarks with long-horizon manipulation tasks and on a physical robot.

\subsection{Experimental Setup}
\label{sec:settings}

\noindent\textbf{RoboCasa365 Benchmark.} 
RoboCasa365~\cite{nasiriany2026robocasa365} consists of household manipulation tasks in diverse kitchen environments. We evaluate its 50 target tasks in the target kitchens, including 18 atomic tasks, 16 seen composites, and 16 unseen composites. Composite tasks involve sequences of dependent manipulation skills, with up to 15 subtasks, while unseen compositions test generalization to novel skill combinations not present in the policy's training data. We evaluate 10 trials per task, totaling 500 episodes with deterministic scene initialization across methods. We use separate tasks in the pretraining kitchens for development. 

\noindent\textbf{RoboVoLo Benchmark.} 
RoboVoLo~\cite{chen2026volo} is a high-fidelity simulation benchmark of 126 tabletop manipulation tasks in cluttered scenes across four suites: Common Sense, Memory, Complex References, and World Knowledge. The tasks require multi-step execution and reasoning about scene context, prior observations, indirect object references, and general knowledge. The benchmark is introduced together with VoLoAgent, an agent that orchestrates a frozen VLA policy and perception tools. Following the official protocol, we evaluate three trials per task, totaling 378 episodes.

\noindent\textbf{Evaluation Protocol.}
We evaluate task success using simulator-provided success signals, which are hidden from the agent during execution. All methods evaluated in our experiments use identical episode initializations within each benchmark.
Following a protocol similar to OpenRUA~\cite{chu2026openrua}, episodes terminate when the agent calls \texttt{end\_episode}, reaches 500 agent turns, or exceeds the time limit of 120 minutes. 
We report success rates by task category on RoboCasa365 and by suite on RoboVoLo, along with overall success rates averaged across all tasks. 

\noindent\textbf{Agent and Policies.}
We use Claude Opus 5.5 by default, while using Claude Opus 4.6 on RoboVoLo for fair comparison with prior work~\cite{chen2026volo}, both with default adaptive thinking.
In simulation, we use released VLA checkpoints: Xiaomi-Robotics-1~\cite{team2026xiaomi} trained on the RoboCasa365 pretraining split, and $\pi_{0.5}$~\cite{physicalintelligence2025pi05} trained on DROID~\cite{khazatsky2024droid}.
The agent interacts with the environment exclusively through our tool interface, with no shell, file system, or web access. It cannot access simulator code, success signals, or evaluation results.
Each episode starts a fresh agent session, with no information carried over from previous episodes, and agent prompts are shared across tasks.

\begin{table}[t]
\caption{\textbf{Ablations on RoboCasa365.}
All variants use the same 15 of the 50 target tasks with 10 trials each, with Xiaomi-Robotics-1 and Claude Opus 5.5.
Seen denotes seen composites; Comp.\ includes seen and unseen composites.
Wall-clock time, agent inference cost (API list price), and output tokens are means per episode.
}
  \label{tab:ablations}
  \centering
  \footnotesize
  \setlength{\tabcolsep}{1.2pt}%
  \begin{tabular*}{\columnwidth}{@{\extracolsep{\fill}}lccc>{\hspace{5pt}}ccc@{}}
    \toprule
    & \multicolumn{3}{c}{\textbf{Success (\%) $\uparrow$}} & \multicolumn{3}{c}{\hspace{5pt}\textbf{Efficiency $\downarrow$}} \\
    \cmidrule(lr){2-4} \cmidrule(l{9pt}){5-7}
    Method & Seen & Comp. & Overall & Time & Cost & Tokens \\
    & & & & (min) & (\$) & (K) \\
    \midrule
    \textbf{\ourmodel (Ours)} & 76.0 & 78.0 & 80.0 & 11.2 & 2.16 & 22.7 \\
    \midrule
    \multicolumn{7}{@{}l}{\emph{Agent and Policy}} \\
    \hspace{0.5em}w/o Agent (policy alone) & 36.0 & 28.0 & 41.3 & 3.4 & -- & -- \\
    \hspace{0.5em}w/o Agent (policy, 3 attempts) & 44.0 & 43.0 & 53.3 & 8.3 & -- & -- \\
    \hspace{0.5em}w/o Policy (agent alone) & 56.0 & 70.0 & 68.0 & 10.9 & 3.35 & 38.6 \\
    \hspace{0.5em}w/o Policy (basic tools) & 54.0 & 62.0 & 63.3 & 24.6 & 7.75 & 92.5 \\
    \midrule
    \multicolumn{7}{@{}l}{\emph{Execution Feedback}} \\
    \hspace{0.5em}w/o Structured Feedback & 66.0 & 73.0 & 77.3 & 11.9 & 2.04 & 23.3 \\
    \hspace{0.5em}w/o Visual Verification & 72.0 & 68.0 & 74.7 & 10.0 & 1.19 & 13.5 \\
    \midrule
    \multicolumn{7}{@{}l}{\emph{Recovery and Intervention}} \\
    \hspace{0.5em}w/o Direct Control & 40.0 & 39.0 & 52.0 & 12.3 & 0.31 & 3.5 \\
    \hspace{0.5em}w/o Depth Queries & 68.0 & 74.0 & 76.0 & 12.9 & 2.46 & 27.9 \\
    \midrule
    \multicolumn{7}{@{}l}{\emph{Privileged Termination}} \\
    \hspace{0.5em}w/  Oracle Success Signal & 82.0 & 90.0 & 93.3 & 11.1 & 2.00 & 22.1 \\
    \bottomrule
  \end{tabular*}
\end{table}

\subsection{Ablation Studies}
\label{sec:ablations}

We conduct ablation studies on RoboCasa365 to investigate the contribution of individual components of \ourmodel to task success and execution efficiency. All ablations use a subset of 15 of the 50 target tasks with 10 trials per task and identical scene initializations (see Appendix~\ref{sec:supp-ablations}).

\noindent\textbf{Agent and Policy.}
We first examine the complementary roles of the pretrained VLA and agentic control (top block of \cref{tab:ablations}).
The policy alone achieves 41.3\% success in 3.4 minutes per episode. Allowing up to two retries upon failure increases success to 53.3\% at 8.3 minutes per episode.
We further evaluate two agent-only configurations: one retaining our full toolset (\emph{w/o Policy}) and one restricted to basic observation and motion commands~\cite{sharma2026roboarcade} (\emph{basic tools}). The former achieves 68.0\% success. Restricting the toolset reduces success to 63.3\% while more than doubling both episode duration and inference cost.
By combining both, \ourmodel achieves higher success (80.0\%) than either component alone while reducing inference cost per episode by 35\% compared with the full-toolset agent.
Compared with the basic-tools agent, \ourmodel improves success by 16.7 percentage points while reducing episode duration, inference cost, and output token consumption by factors of 2.2, 3.6, and 4.1, respectively (see \cref{fig:teaser}, bottom right).

\begin{table}[t]
\caption{\textbf{Policy and agent generalization on RoboCasa365.} Overall success (\%) on the 15 ablation tasks. Left: frozen policies alone and within \ourmodel, with Claude Opus 5.5. Right: agent models with Xiaomi-Robotics-1, and agent inference cost per episode. Full results are in Appendix~\ref{sec:supp-ablations}.}
  \label{tab:generalization}
  \centering
  \footnotesize
  \setlength{\tabcolsep}{2.5pt}%
  \resizebox{\columnwidth}{!}{%
  \begin{tabular}{@{}lcc@{\hspace{6pt}}|@{\hspace{6pt}}lcc@{}}
    \toprule
    Policy & Alone & \ourmodel & Agent & Success & Cost (\$) \\
    \midrule
    Xiaomi-Robotics-1 & 41.3 & 80.0 & Claude Opus 5.5 & 80.0 & 2.16 \\
    RLDX-1 & 24.0 & 66.7 & Claude Opus 4.6 & 58.7 & 13.46 \\
    GR00T N1.5 & 8.7 & 67.3 & GPT-6.2 Astra & 79.3 & 1.24 \\
    $\pi_{0.5}$ & 6.7 & 76.0 & Qwen3.8-27B & 52.7 & -- \\
    \bottomrule
  \end{tabular}}
\end{table}

\noindent\textbf{Execution Feedback.}
We next ablate the two sources of execution feedback of \cref{sec:monitor} (second block of \cref{tab:ablations}).
Removing structured feedback (\emph{w/o Structured Feedback}) eliminates explicit information about policy termination and robot state transitions, reducing overall success to 77.3\%.
Disabling visual verification (\emph{w/o Visual Verification}) has a larger impact, reducing overall success to 74.7\%.
Since the agent does not observe the scene during policy execution, our compact visual summary enables retrospective assessment of progress and failure causes.
At an additional inference cost of \$0.97 per episode, visual verification improves composite task success from 68.0\% to 78.0\%.

\noindent\textbf{Recovery and Intervention.}
We next analyze the contribution of direct intervention introduced in \cref{sec:intervene} (third block of \cref{tab:ablations}).
Removing direct control (\emph{w/o Direct Control}) leads to the largest performance drop among all proposed components, reducing overall success to 52.0\%.
Direct control serves two purposes: restoring scene configurations that allow the policy to resume execution and completing subtasks that the policy fails to execute.
By selectively intervening when policy execution is insufficient, \ourmodel doubles composite task success from 39.0\% to 78.0\%.
Metric depth queries ground motion targets in 3D space, improving overall success from 76.0\% to 80.0\% while reducing episode duration and inference cost.

 \noindent\textbf{Privileged Termination.}
\ourmodel determines task completion solely from robot-accessible observations (\cref{sec:monitor}).
We assess the impact of this requirement in \emph{w/ Oracle Success Signal} (\cref{tab:ablations}) by providing the agent with the simulator's success signal and terminating execution once the success predicate is satisfied.
Overall success increases from 80.0\% to 93.3\%, with comparable output token consumption.
All remaining failures arise from irrecoverable scene configurations, where required objects fall beyond the robot's reach during execution.
Upon inspection of the episodes solved only with the oracle signal, we find that \ourmodel without oracle feedback terminates most of them after judging the task complete or likely complete.
A substantial part of the performance gap thus reflects access to simulator-specific success feedback rather than the ability to recover from execution failures.

\noindent\textbf{Policies and Agents.}
\ourmodel is not tied to a specific policy or agent model (\cref{tab:generalization}).
With the agent fixed, all four frozen VLAs improve substantially, including weak policies such as $\pi_{0.5}$ (6.7\% to 76.0\%), at a higher inference cost due to more frequent intervention.
With the policy fixed, every agent, including models from another provider and an open-weight model, improves upon the policy alone, and success increases with agent capability (see Appendix~\ref{sec:supp-ablations}).

\subsection{Main Results}
\label{sec:sim_experiments}

\begin{table}[t]
\caption{\textbf{RoboCasa365 results.}
Success rates (\%) on the 50 target tasks, grouped into atomic, seen composite (Seen), and unseen composite (Unseen) tasks.
Single-action models and \ourmodel (Xiaomi-Robotics-1, Claude Opus 5.5) are evaluated on identical task initializations over 10 trials per task.
Other results are from the respective publications ($^\dagger$from~\cite{team2026omnibrain}).
Best results are in \textbf{bold}, gray uses the simulator's success signal.
$^\S$Composites combined.}
  \label{tab:robocasa365}
  \centering
  \footnotesize
  \setlength{\tabcolsep}{3pt}%
  \begin{tabularx}{\columnwidth}{@{}l*{4}{>{\centering\arraybackslash}X}@{}}
    \toprule
    Method & Atomic & Seen & Unseen & Overall \\
    \midrule
    \multicolumn{5}{@{}l}{\emph{Single-action models}} \\
    Xiaomi-Robotics-1~\cite{team2026xiaomi} & 81.1 & 53.8 & 23.1 & 53.8 \\
    RLDX-1~\cite{kim2026rldx} & 68.3 & 19.4 & 9.4 & 33.8 \\
    GR00T N1.5~\cite{gr00tn1_2025} & 47.2 & 13.8 & 2.5 & 22.2 \\
    $\pi_{0.5}$~\cite{physicalintelligence2025pi05} & 43.3 & 5.0 & 1.9 & 17.8 \\
    \midrule
    \multicolumn{5}{@{}l}{\emph{Code-as-policy + VLM}} \\
    OpenRUA~\cite{chu2026openrua} & 61.1 & 26.3 & 28.1 & 39.4 \\
    \midrule
    \multicolumn{5}{@{}l}{\emph{VLM agents}} \\
    \textcolor{gray}{Harness VLA~\cite{zhang2026harness}} & \textcolor{gray}{92.2} & \textcolor{gray}{61.3} & \textcolor{gray}{13.8} & \textcolor{gray}{57.2} \\
    \textcolor{gray}{PyRUA-Lean~\cite{si2026fewer}} & \textcolor{gray}{86.7} & \multicolumn{2}{c}{\textcolor{gray}{39.4\rlap{$^\S$}}} & \textcolor{gray}{--} \\
    GPT-5.6-Sol~\cite{openai2026gpt56}$^\dagger$ & 81.1 & 45.0 & 27.5 & 52.4 \\
    OmniBrain-0 (RSI)~\cite{team2026omnibrain}  & 74.4 & 36.3 & 15.0 & 43.2 \\
    AdaRSI~\cite{wang2026adarsi} & 79.7 & 49.0 & 13.8 & 48.8 \\
    \textbf{\ourmodel (Ours)} & \textbf{88.9} & \textbf{68.8} & \textbf{54.4} & \textbf{71.4} \\
    \bottomrule
  \end{tabularx}
\end{table}

\noindent\textbf{RoboCasa365 Results.} 
\Cref{tab:robocasa365} compares \ourmodel with single-action models, code-as-policy approaches, and VLM agents on the 50 RoboCasa365 target tasks.
\ourmodel achieves the highest reported overall success rate (71.4\%), outperforming the best competing method (Harness VLA, 57.2\%) by 14.2 percentage points. The gains are particularly pronounced on unseen compositions, where \ourmodel nearly doubles the success rate of the best competing method (OpenRUA, 54.4\% vs.\ 28.1\%).
On atomic tasks, Harness VLA achieves a higher success rate (92.2\% vs.\ 88.9\%), but under a more favorable evaluation protocol. It exploits the simulator's success signal and practices each task on seed 0 before evaluation.
As shown in \cref{sec:ablations}, such privileged feedback substantially improves the success rate of \ourmodel.
OpenRUA~\cite{chu2026openrua}, which follows a similar observation-only protocol without a learned policy, achieves 39.4\% overall success.
Compared with the underlying frozen Xiaomi-Robotics-1 policy, \ourmodel improves overall success by 17.6 percentage points, with the largest gain on unseen compositions (31.3 percentage points). 

\begin{table}[t]
    \caption{\textbf{RoboVoLo results.} Task success rates (\%) across four suites: Common Sense (CS), Memory (Mem.), Complex References (CR), and World Knowledge (WK), evaluated over three trials per task; \ourmodel uses $\pi_{0.5}$ and Claude Opus 4.6. Results of the other methods are taken from~\cite{chen2026volo}.}
  \label{tab:robovolo}
  \centering
  \footnotesize
  \setlength{\tabcolsep}{3pt}%
  \begin{tabular*}{\columnwidth}{@{\extracolsep{\fill}}lccccc@{}}
    \toprule
    Method & CS & Mem. & CR & WK & Overall \\
    \midrule
    \multicolumn{6}{@{}l}{\emph{Single-action models}} \\
    $\pi_{0.5}$~\cite{physicalintelligence2025pi05} & 11.1 & 13.1 & 16.7 & 9.4 & 12.6 \\
    $\pi_0$-FAST~\cite{pertsch2025fast} & 3.3 & 8.3 & 7.3 & 0.0 & 4.6 \\
    MolmoBot~\cite{deshpande2026molmobot} & 6.7 & 22.6 & 5.2 & 4.2 & 9.3 \\
    MolmoAct2~\cite{fang2026molmoact2} & 3.3 & 9.5 & 2.1 & 1.0 & 3.8 \\
    DreamZero~\cite{ye2026dreamzero} & 13.3 & 15.9 & 4.2 & 3.1 & 8.8 \\
    \midrule
    \multicolumn{6}{@{}l}{\emph{Code-as-policy + VLM}} \\
    CaP-X~\cite{fu2026capx} & 15.6 & 15.5 & 7.3 & 2.1 & 9.8 \\
    \midrule
    \multicolumn{6}{@{}l}{\emph{TAMP + VLM}} \\
    TiPToP~\cite{shen2026tiptop} & 3.3 & 1.2 & 20.8 & 22.9 & 12.6 \\
    \midrule
    \multicolumn{6}{@{}l}{\emph{VLM agents}} \\
    VoLoAgent~\cite{chen2026volo} & 54.4 & 36.9 & 51.0 & 25.0 & 41.8 \\
    \textbf{\ourmodel (Ours)} & \textbf{68.8} & \textbf{52.2} & \textbf{60.4} & \textbf{40.6} & \textbf{55.6} \\
    \bottomrule
  \end{tabular*}
\end{table}

\begin{figure}[t]
  \centering
  \includegraphics[width=\linewidth]{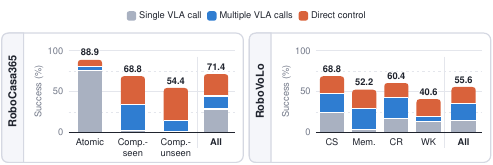}
  \caption{\textbf{Success by execution mode.} Success rate (\%) of \ourmodel, split by how successful episodes were solved: with a single VLA call, multiple VLA calls (without direct control), or with direct robot control by the agent.}
  \label{fig:modes}
\end{figure}

\noindent\textbf{RoboVoLo Results.}
\Cref{tab:robovolo} compares \ourmodel with prior methods across the four RoboVoLo task suites.
\ourmodel achieves the highest reported success rate in all four suites, reaching 55.6\% overall success, an improvement of 43.0 percentage points over the underlying frozen $\pi_{0.5}$ policy.
Compared with VoLoAgent~\cite{chen2026volo}, which uses the same VLA policy and agent model, \ourmodel consistently improves performance across all four suites, with an overall gain of 13.8 percentage points.
Executions are shown in Appendix~\ref{sec:supp-sim-qualitative}.

\noindent\textbf{Execution Analysis.}
We analyze agent involvement across three execution modes: single policy calls, multiple policy calls without direct control, and execution involving direct intervention (\cref{fig:modes}).
On RoboCasa365, most successful atomic episodes require a single policy call, while direct control becomes more prevalent on composite tasks, particularly unseen compositions, where policy generalization is limited.
On RoboVoLo, where task complexity is more comparable across suites, execution modes are more evenly distributed.
World Knowledge and Memory, the suites with the largest gains over VoLoAgent, also exhibit the highest reliance on direct control (51.3\% and 44.7\%, respectively), reflecting difficulties in executing agent-generated instructions and error accumulation over long action sequences.
Across both benchmarks, nearly two-thirds of successful episodes rely exclusively on learned motor skills, demonstrating how \ourmodel selectively engages both policy execution and direct control according to policy capabilities and task demands (see Appendix~\ref{sec:supp-sim}).

\begin{table}[t]
\caption{\textbf{Real-world manipulation results.}
Success and partial-credit scores (\%) over 10 trials per task, ordered by increasing task complexity. The fine-tuned $\pi_{0.5}$ policy remains frozen during evaluation; the agent is Claude Opus 5.5.
\emph{VLA-only} denotes success without direct control.
\emph{Seen tasks} aggregates the four fine-tuning tasks; \emph{Store socks in drawer} is unseen.}
  \label{tab:realrobot}
  \centering
  \footnotesize
  \setlength{\tabcolsep}{1.5pt}%
  \begin{tabularx}{\columnwidth}{@{}l*{5}{>{\centering\arraybackslash}X}@{}}
    \toprule
    & \multicolumn{3}{c}{Success} & \multicolumn{2}{c}{Score} \\
    \cmidrule(lr){2-4} \cmidrule(lr){5-6}
      Task & $\pi_{0.5}$ & \mbox{VLA-only} & \ourmodel & $\pi_{0.5}$ & \ourmodel \\
      \midrule
      Place banana in box & 20.0 & 80.0 & 100.0 & 27.5 & 100.0 \\
      Sort 3 fruits & 20.0 & 20.0 & 100.0 & 53.3 & 100.0 \\
      Nest 3 cups & 20.0 & 50.0 & 90.0 & 57.5 & 97.5 \\
      Stack 3 cubes & 0.0 & 0.0 & 100.0 & 35.0 & 100.0 \\
      Store socks in drawer & 0.0 & 0.0 & 80.0 & 0.0 & 95.5 \\
      \midrule
      Seen tasks & 15.0 & 37.5 & \textbf{97.5} & 43.3 & \textbf{99.4} \\
      Overall & 12.0 & 30.0 & \textbf{94.0} & 34.7 & \textbf{98.6} \\

    \bottomrule
  \end{tabularx}
\end{table}

\subsection{Real-World Experiments}
\label{sec:real}

\noindent\textbf{Real-Robot Deployment.}
We deploy \ourmodel on a UR5 robot equipped with a Weiss WSG50 gripper and three fixed Orbbec Femto Mega RGB-D cameras.
We consider five tabletop manipulation tasks, four requiring long-horizon planning.
The $\pi_{0.5}$ policy~\cite{physicalintelligence2025pi05} is fine-tuned on four tasks using 50 teleoperated demonstrations per task collected with a Meta Quest controller, leaving \emph{Store socks in drawer} unseen by the policy.
We conduct 10 trials per task with randomized object placements and distractors, subject to a 20-minute time limit.
A human evaluator assesses task completion, assigning partial credit for correctly executed grasps and placements. Full success requires completing all steps correctly and in the specified order. Trials that reach the time limit are scored on the steps completed by then.
The agent uses the same perception and control interface as in simulation, with robot-specific adapters providing observations and control primitives. 
For safe deployment, each direct-control motion is planned in joint space and checked against joint-position, velocity, acceleration, workspace, and collision constraints. Motions require human approval before execution, and safety violations are reported to the agent for replanning (see Appendix~\ref{sec:supp-real}).

\noindent \textbf{Results.}
\Cref{tab:realrobot} reports task success, partial-credit scores, and VLA-only success, \ie, success achieved without direct control.
\ourmodel succeeds in 94.0\% of the 50 trials, compared with 12.0\% for $\pi_{0.5}$ alone, with a mean partial-credit score of 98.6\%.
On the four tasks seen by the policy, it improves success from 15.0\% with $\pi_{0.5}$ alone to 97.5\%, an absolute gain of 82.5 percentage points.
While the VLA can execute intermediate steps, as reflected by its 43.3\% partial-credit score, errors often prevent task completion.
By monitoring execution and recovering from these failures, \ourmodel completes all ten \emph{Stack 3 cubes} trials, whereas the policy alone fails every trial.
Of the 47 successful trials, 15 are completed exclusively through VLA calls, while 32 involve direct intervention.
This reflects the ability of \ourmodel to leverage learned motor skills when effective and selectively intervene when the policy fails to grasp or place objects correctly or disturbs the scene during execution.
On the unseen task, where the policy produces no useful motion, \ourmodel achieves 80.0\% success through direct control alone, confirming its versatility in adapting to tasks beyond the policy's training distribution. 

\begin{table}[t]
\caption{\textbf{Execution efficiency of \ourmodel.}
Means over 50 trials and ranges across task-level means.
The remaining $\approx$2\% of episode time corresponds to observation and bookkeeping.
Times exclude operator approval. Per-task results are in Appendix~\ref{sec:supp-real}.}
\label{tab:realrobot_cost}
\centering
\footnotesize
\begin{tabular*}{\columnwidth}{@{\extracolsep{\fill}}lcc@{}}
    \toprule
    \emph{Overall efficiency} & Mean & Range \\
    \midrule
    Duration (min) & 6.5 & 2.0--14.3 \\
    Agent cost (\$) & 1.16 & 0.19--3.05 \\
    Direct-control motions & 19.0 & 2.3--42.3 \\
    \midrule
    \emph{Episode time breakdown} & Time (s) & Share (\%) \\
    \midrule
    Agent inference & 190 & 49 \\
    VLA execution & 70 & 18 \\
    Direct control & 122 & 31 \\
    \bottomrule
\end{tabular*}
\end{table}

\noindent\textbf{Efficiency and Safety.}
\Cref{tab:realrobot_cost} reports the execution time and inference cost of \ourmodel on the physical robot. Episodes take 6.5 minutes on average, with only three of the 50 trials reaching the time limit. Agent inference accounts for approximately 49\% of the average episode time, followed by direct control at 31\% and VLA execution at 18\%. The mean agent inference cost is \$1.16 per episode, ranging from \$0.19 for \emph{Place banana in box} to \$3.05 for \emph{Store socks in drawer}, where the agent performs the whole task through direct control. 
This variation reflects the adaptive level of agent involvement in \ourmodel according to task demands and policy capabilities, while agent inference remains the main bottleneck for further efficiency improvements.
All reported times exclude the time spent awaiting operator approval of direct-control motions. Across all episodes, the agent executes 951 direct-control motions (19.0 per episode), with no motions rejected by the operator. The motion planner rejects 18 proposed motions due to safety constraints, prompting the agent to replan.

\begin{figure}[t]
  \centering
  \includegraphics[width=\linewidth]{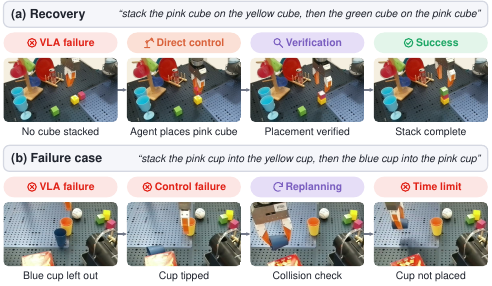}
    \caption{\textbf{Real-world manipulation examples.}
    (a) \textit{Successful recovery}: after the VLA fails to stack the cubes, \ourmodel intervenes through direct control, verifies the placement, and completes the task.
    (b) \textit{Failure case}: the agent tips a cup during manipulation and attempts recovery, but several grasp poses are rejected as unsafe and the episode reaches the time limit before the cup is placed.
    }
  \label{fig:realrobot}
\end{figure}

\noindent\textbf{Qualitative Analysis.}
The agent identifies successful placements and failed grasps from robot observations and adapts its motions to physical constraints. Interventions range from local corrections that enable the VLA to resume execution to direct completion of subtasks that the policy fails to achieve. \Cref{fig:realrobot}a illustrates successful recovery from a failed cube-stacking attempt. The remaining challenges in our experiments primarily concern physical execution rather than task understanding, particularly under noisy depth measurements, complex object reorientations, and obstacles. For instance, in one \emph{Nest 3 cups} trial (\cref{fig:realrobot}b), the agent inadvertently tips the final cup and reaches the time limit while attempting recovery, with four grasp poses rejected for potential wrist--table collisions. Nevertheless, the agent uses this feedback to revise its approach and explore alternative manipulation strategies.

\section{Conclusion}
\label{sec:conclusion}

We introduced \ourmodel, a closed-loop agentic framework for efficient long-horizon robotic manipulation with frozen VLA policies.
Through flexible policy invocation, structured execution feedback, and sensor-grounded intervention, \ourmodel adapts execution to task demands and policy capabilities without relying on privileged information.
Our experiments demonstrate that selectively combining learned motor skills with agent-driven control substantially improves task success across simulation benchmarks and real-world tasks while reducing inference cost relative to agent-only execution.
Future directions include anticipatory simulation for safer execution, richer 3D representations for more precise spatial grounding, and steerable VLAs for finer-grained intervention through agent feedback. Specialized agent training could further improve execution efficiency by reducing reasoning latency and inference cost.

\section*{LLM Usage Statement}
Large language models are a core component of the proposed framework, where they perform task planning, execution monitoring, and robot control; on the physical robot, all agent-commanded motions pass through dedicated safety checks and human approval. We additionally used LLM-based tools to assist with manuscript organization and language editing. All scientific contributions, experiments, and conclusions are the authors' own, and the authors take full responsibility for the content of the paper.

\medskip
\noindent\textbf{Acknowledgements.} This work was granted access to the HPC resources of IDRIS under the allocation 2026-AD011015419R2 made by GENCI. We acknowledge the EuroHPC Joint Undertaking for awarding this project access to the EuroHPC supercomputer LUMI, hosted by CSC (Finland) and the LUMI consortium through a EuroHPC Benchmark Access call. This work was funded in part by the French government under management of Agence Nationale de la Recherche as part of the ``France 2030'' program, reference ANR-23-IACL-0008 (PR[AI]RIE-PSAI project), by the ANR project 3D-GEM (ANR-25-CE23-7777-01), by Paris \^Ile-de-France R\'egion in the frame of the DIM AI4IDF, and by the European Union's Horizon Europe projects FRONTIER (No. 101097822) and ELLIOT (No. 101214398). Cordelia Schmid would like to acknowledge the support by the K\"orber European Science Prize.

{
    \small
    \bibliographystyle{ieeenat_fullname}
    \bibliography{arxiv}

\begin{thebibliography}{47}
\providecommand{\natexlab}[1]{#1}
\providecommand{\url}[1]{\texttt{#1}}
\expandafter\ifx\csname urlstyle\endcsname\relax
  \providecommand{\doi}[1]{doi: #1}\else
  \providecommand{\doi}{doi: \begingroup \urlstyle{rm}\Url}\fi

\bibitem[Ahn et~al.(2022)Ahn, Brohan, Brown, Chebotar, Cortes, et~al.]{ahn2022saycan}
Michael Ahn, Anthony Brohan, Noah Brown, Yevgen Chebotar, Omar Cortes, et~al.
\newblock {Do As I Can, Not As I Say}: Grounding language in robotic affordances.
\newblock In \emph{Conference on Robot Learning (CoRL)}, pages 287--318. PMLR, 2022.

\bibitem[{Anthropic}(2026)]{anthropic2026claude}
{Anthropic}.
\newblock Claude.
\newblock \url{https://claude.ai}, 2026.
\newblock Large language model.

\bibitem[Bjorck et~al.(2025)Bjorck, Casta{\~n}eda, Cherniadev, Da, Ding, et~al.]{gr00tn1_2025}
Johan Bjorck, Fernando Casta{\~n}eda, Nikita Cherniadev, Xingye Da, Runyu Ding, et~al.
\newblock {GR00T} {N1}: An open foundation model for generalist humanoid robots.
\newblock \emph{arXiv preprint arXiv:2503.14734}, 2025.

\bibitem[Brohan et~al.(2023)Brohan, Brown, Carbajal, Chebotar, Chen, et~al.]{brohan2023rt2}
Anthony Brohan, Noah Brown, Justice Carbajal, Yevgen Chebotar, Xi Chen, et~al.
\newblock {RT-2}: {Vision-Language-Action} models transfer web knowledge to robotic control.
\newblock In \emph{Conference on Robot Learning (CoRL)}, 2023.

\bibitem[Chen et~al.(2026{\natexlab{a}})Chen, Hadfield, Zook, Uy, Song, et~al.]{chen2026volo}
Siyi Chen, Hugo Hadfield, Alex Zook, Mikaela~Angelina Uy, Chan~Hee Song, et~al.
\newblock {VoLo}: A physical orchestrator for open-vocabulary long-horizon manipulation.
\newblock \emph{arXiv preprint arXiv:2606.07723}, 2026{\natexlab{a}}.

\bibitem[Chen et~al.(2026{\natexlab{b}})Chen, Bai, Cao, Zeng, Lin, et~al.]{chen2026show}
Yanzhe Chen, Zechen Bai, Zhijun Cao, Wenzheng Zeng, Kevin~Qinghong Lin, et~al.
\newblock {Show-Harness}: Just a {VLM} agent can play robots.
\newblock \emph{arXiv preprint arXiv:2609.10522}, 2026{\natexlab{b}}.

\bibitem[Chu et~al.(2026)Chu, Barr, Goues, O'Hearn, Harman, Sarro, and Ye]{chu2026openrua}
Zhaoyang Chu, Earl~T Barr, Claire~Le Goues, Peter O'Hearn, Mark Harman, Federica Sarro, and He Ye.
\newblock {OpenRUA}: Robot-use agents are zero-shot visuomotor policies.
\newblock \emph{arXiv preprint arXiv:2610.02459}, 2026.

\bibitem[Comanici et~al.(2025)Comanici, Bieber, Schaekermann, Pasupat, Sachdeva, et~al.]{comanici2025gemini}
Gheorghe Comanici, Eric Bieber, Mike Schaekermann, Ice Pasupat, Noveen Sachdeva, et~al.
\newblock Gemini 2.5: Pushing the frontier with advanced reasoning, multimodality, long context, and next generation agentic capabilities.
\newblock \emph{arXiv preprint arXiv:2507.06261}, 2025.

\bibitem[Deshpande et~al.(2026)Deshpande, Guru, Hendrix, Jauhri, Eftekhar, et~al.]{deshpande2026molmobot}
Abhay Deshpande, Maya Guru, Rose Hendrix, Snehal Jauhri, Ainaz Eftekhar, et~al.
\newblock {MolmoB0T}: Large-scale simulation enables zero-shot manipulation.
\newblock In \emph{Conference on Robot Learning (CoRL)}, 2026.

\bibitem[Du et~al.(2026)Du, Guo, Zhang, Wang, Dong, et~al.]{du2026sera}
Tingwen Du, Haoyu Guo, Hanxue Zhang, Xuanxu Wang, Junting Dong, et~al.
\newblock From {VLM} planners to robotic agents: Self-evolving harnesses for history-dependent manipulation.
\newblock \emph{arXiv preprint arXiv:2610.29560}, 2026.

\bibitem[Duan et~al.(2025)Duan, Pumacay, Kumar, Wang, Tian, et~al.]{duan2025aha}
Jiafei Duan, Wilbert Pumacay, Nishanth Kumar, Yi~Ru Wang, Shulin Tian, et~al.
\newblock {AHA}: A vision-language-model for detecting and reasoning over failures in robotic manipulation.
\newblock In \emph{International Conference on Learning Representations (ICLR)}, 2025.

\bibitem[Fang et~al.(2026)Fang, Duan, Clay, Wang, Liu, et~al.]{fang2026molmoact2}
Haoquan Fang, Jiafei Duan, Donovan Clay, Sam Wang, Shuo Liu, et~al.
\newblock {MolmoAct2}: Action reasoning models for real-world deployment.
\newblock In \emph{Conference on Robot Learning (CoRL)}, 2026.

\bibitem[Fu et~al.(2026)Fu, Yu, El-Refai, Kou, Xue, et~al.]{fu2026capx}
Letian Fu, Justin Yu, Karim El-Refai, Ethan Kou, Haoru Xue, et~al.
\newblock {CaP-X}: A framework for benchmarking and improving coding agents for robot manipulation.
\newblock In \emph{Proceedings of the International Conference on Machine Learning (ICML)}, pages 32155--32212, 2026.

\bibitem[Grauman et~al.(2022)Grauman, Westbury, Byrne, Chavis, Furnari, et~al.]{grauman2022ego4d}
Kristen Grauman, Andrew Westbury, Eugene Byrne, Zachary Chavis, Antonino Furnari, et~al.
\newblock {Ego4D}: Around the world in 3,000 hours of egocentric video.
\newblock In \emph{Proceedings of the IEEE/CVF conference on computer vision and pattern recognition}, pages 18995--19012, 2022.

\bibitem[Hu et~al.(2026)Hu, Shridhar, Lu, Shah, Chiang, Tan, and Xie]{hu2026matters}
Jiaheng Hu, Mohit Shridhar, Caden Lu, Dhruv Shah, Hao-Tien~Lewis Chiang, Jie Tan, and Annie Xie.
\newblock What matters in orchestrating robot policies: A systematic study of hierarchical {VLA} agents.
\newblock \emph{arXiv preprint arXiv:2606.10267}, 2026.

\bibitem[Huang et~al.(2026)Huang, Zhang, Chen, Li, Wang, et~al.]{huang2026scaling}
Runhan Huang, Xiangcheng Zhang, Haoyu Chen, Yitong Li, Yen-Jen Wang, et~al.
\newblock Scaling online exploration for robot agents.
\newblock \emph{arXiv preprint arXiv:2610.22496}, 2026.

\bibitem[Huang et~al.(2023{\natexlab{a}})Huang, Wang, Zhang, Li, Wu, and Fei-Fei]{huang2023voxposer}
Wenlong Huang, Chen Wang, Ruohan Zhang, Yunzhu Li, Jiajun Wu, and Li Fei-Fei.
\newblock {VoxPoser}: Composable {3D} value maps for robotic manipulation with language models.
\newblock In \emph{Proceedings of the Conference on Robot Learning (CoRL)}, pages 540--562, 2023{\natexlab{a}}.

\bibitem[Huang et~al.(2023{\natexlab{b}})Huang, Xia, Xiao, Chan, Liang, et~al.]{huang2023innermonologue}
Wenlong Huang, Fei Xia, Ted Xiao, Harris Chan, Jacky Liang, et~al.
\newblock {Inner Monologue}: Embodied reasoning through planning with language models.
\newblock In \emph{Proceedings of the Conference on Robot Learning (CoRL)}, pages 1769--1782, 2023{\natexlab{b}}.

\bibitem[Jedlicki et~al.(2026)Jedlicki, Sethi, and Yang]{jedlicki2026can}
Jack~B Jedlicki, Amish Sethi, and Heng Yang.
\newblock Can a frontier {VLM} serve as a robot policy for memory-dependent manipulation?
\newblock \emph{arXiv preprint arXiv:2610.17350}, 2026.

\bibitem[Khazatsky et~al.(2024)Khazatsky, Pertsch, Nair, Balakrishna, Dasari, et~al.]{khazatsky2024droid}
Alexander Khazatsky, Karl Pertsch, Suraj Nair, Ashwin Balakrishna, Sudeep Dasari, et~al.
\newblock {DROID}: A large-scale in-the-wild robot manipulation dataset.
\newblock In \emph{Proceedings of Robotics: Science and Systems (RSS)}, 2024.

\bibitem[Kim et~al.(2026{\natexlab{a}})Kim, Jang, Koo, Jang, Kim, et~al.]{kim2026rldx}
Dongyoung Kim, Huiwon Jang, Myungkyu Koo, Suhyeok Jang, Taeyoung Kim, et~al.
\newblock {RLDX-1}: Technical report.
\newblock \emph{arXiv preprint arXiv:2605.03269}, 2026{\natexlab{a}}.

\bibitem[Kim et~al.(2024)Kim, Pertsch, Karamcheti, Xiao, Balakrishna, et~al.]{kim2024openvla}
Moo~Jin Kim, Karl Pertsch, Siddharth Karamcheti, Ted Xiao, Ashwin Balakrishna, et~al.
\newblock {OpenVLA}: An open-source vision-language-action model.
\newblock In \emph{Conference on Robot Learning (CoRL)}, 2024.

\bibitem[Kim et~al.(2026{\natexlab{b}})Kim, Gao, Lin, Lin, Ge, et~al.]{kim2026cosmos}
Moo~Jin Kim, Yihuai Gao, Tsung-Yi Lin, Yen-Chen Lin, Yunhao Ge, et~al.
\newblock {Cosmos Policy}: Fine-tuning video models for visuomotor control and planning.
\newblock In \emph{Proceedings of the International Conference on Learning Representations (ICLR)}, 2026{\natexlab{b}}.

\bibitem[Lei et~al.(2026)Lei, Liu, Xiong, Xiong, Ding, et~al.]{lei2026towards}
Zixing Lei, Changxing Liu, Yichen Xiong, Minhao Xiong, Yuanzhuo Ding, et~al.
\newblock Towards long-horizon embodied agents with tool-aligned vision-language-action models.
\newblock \emph{arXiv preprint arXiv:2605.13119}, 2026.

\bibitem[Liang et~al.(2023)Liang, Huang, Xia, Xu, Hausman, et~al.]{liang2023code}
Jacky Liang, Wenlong Huang, Fei Xia, Peng Xu, Karol Hausman, et~al.
\newblock {Code as Policies}: Language model programs for embodied control.
\newblock In \emph{2023 IEEE International conference on robotics and automation (ICRA)}, pages 9493--9500. IEEE, 2023.

\bibitem[Lu et~al.(2026)Lu, Wu, Kou, Fu, Xiao, et~al.]{lu2026aspire}
Runyu Lu, Yubo Wu, Ethan Kou, Letian Fu, Wenli Xiao, et~al.
\newblock {ASPIRE}: Agentic /skills discovery for robotics.
\newblock \emph{arXiv preprint arXiv:2607.00272}, 2026.

\bibitem[Mittal et~al.(2025)Mittal, Roth, Tigue, Richard, Zhang, et~al.]{mittal2025isaac}
Mayank Mittal, Pascal Roth, James Tigue, Antoine Richard, Octi Zhang, et~al.
\newblock {Isaac Lab}: A {GPU}-accelerated simulation framework for multi-modal robot learning.
\newblock \emph{arXiv preprint arXiv:2511.04831}, 2025.

\bibitem[Nasiriany et~al.(2026)Nasiriany, Nasiriany, Maddukuri, and Zhu]{nasiriany2026robocasa365}
Soroush Nasiriany, Sep Nasiriany, Abhiram Maddukuri, and Yuke Zhu.
\newblock {RoboCasa365}: A large-scale simulation framework for training and benchmarking generalist robots.
\newblock In \emph{International Conference on Learning Representations}, pages 98643--98667, 2026.

\bibitem[{OpenAI}(2026{\natexlab{a}})]{openai2026gpt56}
{OpenAI}.
\newblock {GPT-5.6 System Card}.
\newblock \url{https://deploymentsafety.openai.com/gpt-5-6}, 2026{\natexlab{a}}.

\bibitem[{OpenAI}(2026{\natexlab{b}})]{openai2026gpt62}
{OpenAI}.
\newblock Introducing {GPT-6.2 Astra} and {Sol}.
\newblock \url{https://openai.com/index/introducing-gpt-6-2-astra-sol/}, 2026{\natexlab{b}}.

\bibitem[{OpenAI} et~al.(2023){OpenAI}, Achiam, Adler, Agarwal, Ahmad, et~al.]{achiam2023gpt}
{OpenAI}, Josh Achiam, Steven Adler, Sandhini Agarwal, Lama Ahmad, et~al.
\newblock {GPT-4} technical report.
\newblock \emph{arXiv preprint arXiv:2303.08774}, 2023.

\bibitem[O’Neill et~al.(2024)O’Neill, Rehman, Maddukuri, Gupta, Padalkar, et~al.]{o2024open}
Abby O’Neill, Abdul Rehman, Abhiram Maddukuri, Abhishek Gupta, Abhishek Padalkar, et~al.
\newblock {Open X-Embodiment}: Robotic learning datasets and {RT-X} models.
\newblock In \emph{IEEE International Conference on Robotics and Automation (ICRA)}, pages 6892--6903, 2024.

\bibitem[Pacaud et~al.(2027)Pacaud, Garcia~Pinel, Chen, and Schmid]{pacaud2027guardian}
Paul Pacaud, Ricardo Garcia~Pinel, Shizhe Chen, and Cordelia Schmid.
\newblock Guardian: Detecting robotic manipulation failures with vision-language models.
\newblock In \emph{Proceedings of the IEEE/CVF Winter Conference on Applications of Computer Vision (WACV)}, 2027.

\bibitem[Pertsch et~al.(2025)Pertsch, Stachowicz, Ichter, Driess, Nair, et~al.]{pertsch2025fast}
Karl Pertsch, Kyle Stachowicz, Brian Ichter, Danny Driess, Suraj Nair, et~al.
\newblock {FAST}: Efficient action tokenization for vision-language-action models.
\newblock In \emph{Proceedings of Robotics: Science and Systems}, 2025.

\bibitem[{Physical Intelligence} et~al.(2025){Physical Intelligence}, Black, Brown, Darpinian, Dhabalia, et~al.]{physicalintelligence2025pi05}
{Physical Intelligence}, Kevin Black, Noah Brown, James Darpinian, Karan Dhabalia, et~al.
\newblock {$\pi_{0.5}$}: A vision-language-action model with open-world generalization.
\newblock In \emph{Proceedings of the Conference on Robot Learning (CoRL)}, 2025.

\bibitem[{Qwen Team}(2026)]{qwen38}
{Qwen Team}.
\newblock {Qwen3.8}.
\newblock \url{https://github.com/QwenLM/Qwen3.8}, 2026.

\bibitem[Radford et~al.(2021)Radford, Kim, Hallacy, Ramesh, Goh, et~al.]{radford2021clip}
Alec Radford, Jong~Wook Kim, Chris Hallacy, Aditya Ramesh, Gabriel Goh, et~al.
\newblock Learning transferable visual models from natural language supervision.
\newblock In \emph{International conference on machine learning}, pages 8748--8763. PMLR, 2021.

\bibitem[Sharma et~al.(2026)Sharma, Hu, Kamat, Sadigh, and Bohg]{sharma2026roboarcade}
Satvik Sharma, Hengyuan Hu, Mihika Kamat, Dorsa Sadigh, and Jeannette Bohg.
\newblock {RoboARCade}: Benchmarking agentic robot control.
\newblock \emph{arXiv preprint arXiv:2611.08209}, 2026.

\bibitem[Shen et~al.(2026)Shen, Kumar, Chintalapudi, Lindeborg, Wang, et~al.]{shen2026tiptop}
William Shen, Nishanth Kumar, Sahit Chintalapudi, Ryan Lindeborg, Jie Wang, et~al.
\newblock {TiPToP}: A modular open-vocabulary robot manipulation system that plans.
\newblock \emph{arXiv preprint arXiv:2603.09971}, 2026.

\bibitem[Si et~al.(2026)Si, Bi, Yang, Ni, Huang, et~al.]{si2026fewer}
Ruiyang Si, Jianxin Bi, Shunyu Yang, Rui Ni, Wenbo Huang, et~al.
\newblock Fewer tokens, better action: {GPT-6 Astra} robot agents with 14\% higher success rate but 65\% fewer tokens.
\newblock \emph{arXiv preprint arXiv:2610.01939}, 2026.

\bibitem[Tang et~al.(2026)Tang, Peng, Ding, Shen, and Chen]{tang2026adahvla}
Junyi Tang, Jie Peng, Zezhen Ding, Yuan Shen, and Tianlong Chen.
\newblock {AdaHVLA}: Adaptive harnesses for long-horizon vision-language-action execution.
\newblock \emph{arXiv preprint arXiv:2609.29204}, 2026.

\bibitem[Team et~al.(2026{\natexlab{a}})Team, Luo, He, Li, Xu, et~al.]{team2026omnibrain}
Xiaomi Embodied~Intelligence Team, Yuechen Luo, Chong He, Fang Li, Shaoqing Xu, et~al.
\newblock {OmniBrain-0}: A unified agentic model for embodied intelligence.
\newblock \emph{arXiv preprint arXiv:2610.36013}, 2026{\natexlab{a}}.

\bibitem[Team et~al.(2026{\natexlab{b}})Team, Guo, Jin, Li, Li, et~al.]{team2026xiaomi}
Xiaomi~Robotics Team, Jun Guo, Piaopiao Jin, Jason Li, Peiyan Li, et~al.
\newblock {Xiaomi-Robotics-1}: Scaling vision-language-action models with over {100K} hours of real-world trajectories.
\newblock \emph{arXiv preprint arXiv:2607.15330}, 2026{\natexlab{b}}.

\bibitem[Todorov et~al.(2012)Todorov, Erez, and Tassa]{todorov2012mujoco}
Emanuel Todorov, Tom Erez, and Yuval Tassa.
\newblock {MuJoCo}: A physics engine for model-based control.
\newblock In \emph{2012 IEEE/RSJ international conference on intelligent robots and systems}, pages 5026--5033. IEEE, 2012.

\bibitem[Wang et~al.(2026)Wang, Chang, Ma, Yang, Feng, et~al.]{wang2026adarsi}
Peidong Wang, Ying Chang, Zhiming Ma, Xiaocui Yang, Shi Feng, et~al.
\newblock {AdaRSI}: On-demand recursive self-improvement for embodied agents.
\newblock \emph{arXiv preprint arXiv:2610.20474}, 2026.

\bibitem[Ye et~al.(2026)Ye, Ge, Zheng, Gao, Yu, et~al.]{ye2026dreamzero}
Seonghyeon Ye, Yunhao Ge, Kaiyuan Zheng, Shenyuan Gao, Sihyun Yu, et~al.
\newblock World action models are zero-shot policies.
\newblock In \emph{Proceedings of the Conference on Robot Learning (CoRL)}, 2026.

\bibitem[Zhang et~al.(2026)Zhang, Zhang, Gao, Li, Liu, et~al.]{zhang2026harness}
Yixian Zhang, Huanming Zhang, Feng Gao, Xiao Li, Zhihao Liu, et~al.
\newblock {Harness VLA}: Steering {frozen VLA}s into reliable manipulation primitives via memory-guided agents.
\newblock \emph{arXiv preprint arXiv:2607.08448}, 2026.

\end{thebibliography}
}

\clearpage
\appendix
\maketitleappendix

\noindent This appendix presents implementation details of \ourmodel (\cref{sec:supp-framework}), extended ablation studies (\cref{sec:supp-ablations}), additional simulation results (\cref{sec:supp-sim}), real-world results (\cref{sec:supp-real}), and a discussion of limitations (\cref{sec:supp-limitations}). 
Additional visualizations are included at the end of the document.

\noindent\textbf{Summary of findings.} A central challenge in agentic manipulation~\cite{chen2026volo,zhang2026harness,chu2026openrua} is determining when to rely on learned motor skills and when and how to intervene. \ourmodel addresses this challenge through a unified execution interface that combines structured execution reports, compact visual summaries, and sensor-grounded direct control, enabling adaptive decisions to continue, retry, or intervene using only robot-accessible information. Our experiments provide three key insights. (1) Visual monitoring is particularly valuable when policy generalization is limited: removing visual verification reduces unseen composite success from 80.0\% to 64.0\%. (2) Direct control can restore conditions for effective policy execution: 36.6\% and 66.7\% of intervention-assisted successes on RoboCasa365 and RoboVoLo, respectively, are first achieved during subsequent VLA execution. (3) Agent--policy coordination improves success (80.0\% vs.\ 68.0\%) while reducing agent inference cost (\$2.16 vs.\ \$3.35 per episode) on the RoboCasa365 ablation subset, compared with agent-only execution using the same perception and direct-control tools. Experiments across four VLA policies, five agent models, and three evaluation settings further demonstrate the framework's applicability beyond a single agent--policy configuration.

\section{Framework Implementation}
\label{sec:supp-framework}

\subsection{Environments and Embodiments}

\noindent \textbf{Experimental settings.} \Cref{tab:settings} summarizes the three default evaluation settings. The agent receives an embodiment description (\cref{tab:supp-embodiment}) specifying the arm's reach, the gripper opening, the pose reference point, and the arm joint limits, as well as the base footprint and minimum reachable height for the mobile manipulator. These specifications are obtained exclusively from robot documentation or calibration measurements, without access to privileged simulator state. Adapting \ourmodel to a different embodiment requires updating this description and the specifications used to instantiate the tool descriptions.

\noindent \textbf{RoboCasa365.} RoboCasa365~\cite{nasiriany2026robocasa365} is simulated in MuJoCo~\cite{todorov2012mujoco} using the benchmark's default mobile manipulator: a 7-DoF Franka Panda arm with a Franka Hand gripper on a holonomic base, operating at 20\,Hz. Three robot-mounted RGB-D cameras provide observations: two third-person cameras and one wrist camera, rendered at $448\times448$ pixels. The agent receives $224\times224$ images by default and can request native resolution. 
We evaluate 50 target tasks with 10 trials each (500 episodes) following~\cite{chu2026openrua}.

\noindent \textbf{RoboVoLo.} RoboVoLo~\cite{chen2026volo} is simulated in Isaac Sim~\cite{mittal2025isaac} using the DROID platform~\cite{khazatsky2024droid}, with a fixed-base 7-DoF Franka Panda arm and Robotiq 2F-85 gripper, operating at 15\,Hz. Two RGB-D cameras (shoulder and wrist) provide $1280\times720$ observations. Since the original images are non-square, their aspect ratio is preserved: the agent receives $398\times224$ images by default and $796\times448$ on request. Navigation tools are not exposed because the robot has no mobile base. Following the original benchmark's task and trial setup, we evaluate all 126 tasks with three trials each (378 episodes).

\noindent \textbf{Real Robot.} We use a fixed-base 6-DoF UR5 arm with a Weiss WSG50 gripper, operating at 15\,Hz. Three fixed, calibrated Orbbec Femto Mega RGB-D cameras observe the workspace at $1280\times720$. As these cameras are positioned farther from the workspace than the robot-mounted simulation cameras, the agent receives higher-resolution images ($448\times252$ by default and $896\times504$ on request). Unlike in simulation, contact feedback is unavailable and depth is measured rather than rendered. We evaluate five tasks with 10 trials each (50 trials), following the experimental setup described in \cref{sec:supp-real-setup}.

\begin{table}[t]
\caption{\textbf{Default experimental settings of \ourmodel.} 
Simulation environments, robot embodiments, models, and evaluation configurations for our simulation and real-world experiments.}
  \label{tab:settings}
  \centering
  \small
  \setlength{\tabcolsep}{3pt}%
  \resizebox{\columnwidth}{!}{%
  \begin{tabular}{@{}llll@{}}
    \toprule
    & RoboCasa365~\cite{nasiriany2026robocasa365} & RoboVoLo~\cite{chen2026volo} & Real Robot \\
    \midrule
    Simulator & MuJoCo~\cite{todorov2012mujoco} & Isaac Sim~\cite{mittal2025isaac} & -- \\
    Robot & Franka Panda on a mobile base & Fixed-base Franka Panda & Fixed-base UR5 \\
    Arm DoF & 7 & 7 & 6 \\
    Gripper & Franka Hand & Robotiq 2F-85 & Weiss WSG50 \\
    Control rate & 20\,Hz & 15\,Hz & 15\,Hz \\
    Cameras & 2 third-person, 1 wrist & 1 shoulder, 1 wrist & 3 fixed \\
    \midrule
    Frozen VLA & Xiaomi-Robotics-1~\cite{team2026xiaomi} & $\pi_{0.5}$~\cite{physicalintelligence2025pi05} & $\pi_{0.5}$~\cite{physicalintelligence2025pi05} (fine-tuned) \\
    Agent & Claude Opus 5.5 & Claude Opus 4.6 & Claude Opus 5.5 \\
    Tasks & 50 & 126 & 5 \\
    Trials per task & 10 & 3 & 10 \\
    \bottomrule
  \end{tabular}}
\end{table}

\begin{table*}[t]
\caption{\textbf{Embodiment-specific agent instructions.}
Robot specifications provided to the agent in the system-level instructions for each evaluation platform.
}
\label{tab:supp-embodiment}
\centering
\footnotesize
\begin{tabular}{@{}p{0.11\textwidth}p{0.86\textwidth}@{}}
\toprule
Platform & Robot description \\
\midrule
RoboCasa365 & The arm is a Franka with a two-finger Franka Hand gripper, on a mobile base. The base moves forward, sideways or turns in place; its footprint is 0.7 m by 0.5 m, and the position the tools report is 0.15 m behind its front edge, so it can stop about 0.2 m from a counter. The arm reaches about 0.8 m from the reported base position and lifts the fingertip to at least 1.6 m, but cannot bring it lower than about 0.3 m above the floor; anything farther needs the base to move first.
The gripper opens 8 cm at most. The reported fingertip midpoint lies between the finger pads, about 1 cm short of the fingertips and 3 cm in front of the palm (fingers about 4 cm long): put the part to grasp at that point. The arm has seven joints with these ranges in degrees: shoulder rotation $\pm$166, shoulder tilt $\pm$101, upper-arm roll $\pm$166, elbow $-$176 to $-$4, forearm roll $\pm$166, wrist tilt $-$1 to 215, wrist roll $\pm$166. \\
\midrule
RoboVoLo & The arm is a Franka with a two-finger Robotiq gripper, on a fixed base at a table; it reaches about 0.85 m from its base. The gripper opens 8.5 cm at most. The reported position is the point midway between the fingertips when they are closed. With the gripper open the fingertips end about 1.3 cm short of it; the pads are about 4 cm long: put the part to grasp between the pads. The arm has seven joints with these ranges in degrees: shoulder rotation $\pm$166, shoulder tilt $\pm$101, upper-arm roll $\pm$166, elbow $-$176 to $-$4, forearm roll $\pm$166, wrist tilt $-$1 to 215, wrist roll $\pm$166. \\
\midrule
Real Robot & The arm is a UR5 with a two-finger WSG50 gripper, on a fixed base at a table; it reaches about 0.85 m from its base. The gripper opens about 11 cm at most. The reported position is the midpoint between the two fingertips, at the very end of the jaws (about 14 cm long, 2.5 cm wide and up to 4 cm thick), the point the move tools use: put the part to grasp just behind that point, between the jaws. Three fixed cameras look at the table: agentview faces it from in front of the robot and is the camera the policy uses; right and front look from other sides. This is a real robot: there is no undo.
The arm has six joints with these ranges in degrees: base rotation $\pm$180, shoulder $\pm$180, elbow $\pm$180, wrist 1 $\pm$180, wrist 2 $\pm$180, wrist 3 $\pm$180. \\
\bottomrule
\end{tabular}
\end{table*}

\subsection{Agent and Prompts}
\label{sec:supp-agent}

\noindent \textbf{Agent.} We run the vision-language agent through Claude Code in non-interactive mode, connecting it to our tool server via the Model Context Protocol (MCP). Agent settings are provided in \cref{sec:supp-repro}. The tool server and the basic observation and gripper tools are adapted from RoboARCade~\cite{sharma2026roboarcade}. The agent receives three prompts: system-level instructions, a task prompt, and context-compaction instructions. Within each benchmark, these prompts remain fixed across episodes, except for the task instruction.

\noindent \textbf{Task prompt.} The task prompt (\cref{fig:supp-task-compaction}, top) is provided as the initial user message. It contains the task instruction, clarifies that episode termination is final and provides no subsequent feedback, and asks the agent to state the intended action and its rationale before each tool call and summarize its outcome afterward.

\noindent \textbf{System-level instructions.} The system-level instructions (\cref{fig:supp-guide-robocasa}) comprise five sections: \emph{Robot}, describing the embodiment (\cref{tab:supp-embodiment}); \emph{Images and depth}, specifying camera configurations, depth encoding, and calibration; \emph{Tools}, introducing the available interfaces (\cref{tab:supp-tools}); \emph{Working the task}, defining the execution procedure; and \emph{Finishing}, specifying termination and evaluation conventions. The figure shows the guidance shared across all settings; robot- and policy-specific specifications and benchmark guidance, including atomic-action examples and viewpoint conventions, are instantiated for each setting. Benchmark guidance is written once per benchmark from its public documentation, is identical for all tasks, and contains no task- or episode-specific information; the success signal remains hidden from the agent.

\noindent \textbf{Context compaction.} Long episodes can exceed the agent's available context budget due to repeated tool interactions. At a configured threshold of 278{,}000 tokens, \ourmodel summarizes the interaction history using task-agnostic compaction instructions (\cref{fig:supp-task-compaction}, bottom). These instructions prioritize retaining (1) scene and robot states, including measured object coordinates and articulated-part configurations; (2) task progress, planned subtasks, and policy attempts; (3) execution failures and their diagnoses; and (4) useful knowledge acquired during execution, such as successful approach heights and gripper orientations. Since previous images and tool outputs are not retained after compaction, the agent must obtain fresh scene observations and robot states before acting, prioritizing these observations over potentially outdated summary information. Across 500 RoboCasa365 episodes, compaction occurred 44 times in 32 episodes (6.4\%). Across the 378 RoboVoLo episodes, it occurred 144 times in 132 episodes (34.9\%), at most twice per episode. On the real robot, no trial reached the compaction threshold.

\subsection{Tool Interface}

\begin{figure*}[t]
\centering
\includegraphics[width=\textwidth]{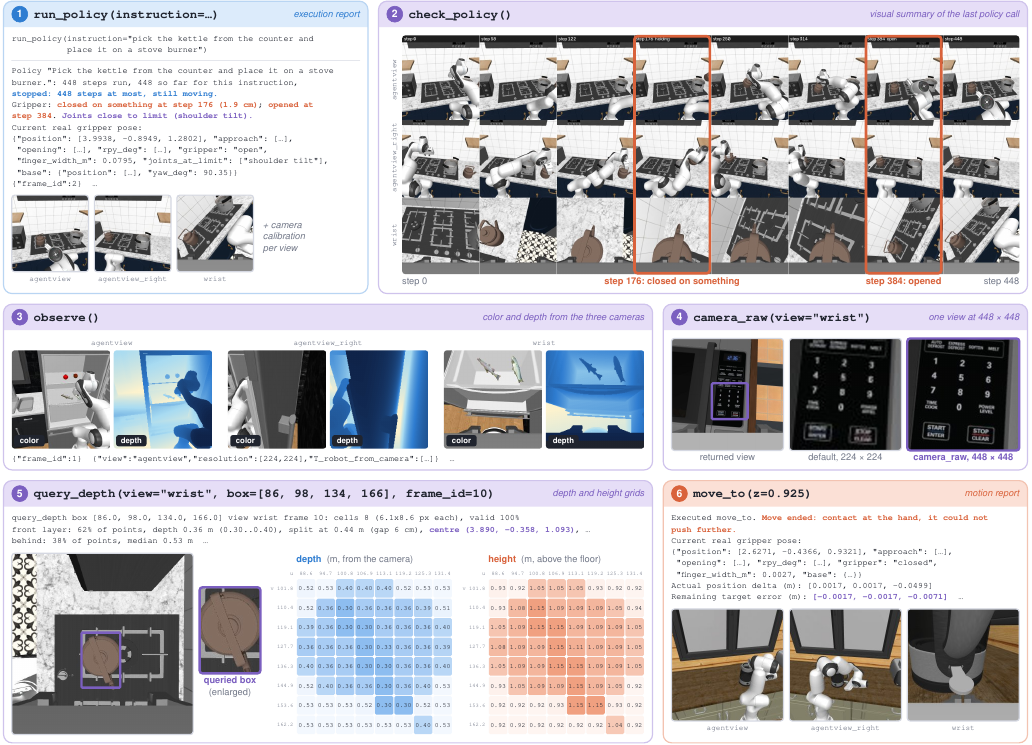}
\caption{\textbf{Representative tool responses on RoboCasa365.}
(1) \texttt{run\_policy} executes the VLA and reports stopping conditions, gripper events, and robot state.
(2) \texttt{check\_policy} provides a visual summary of policy execution.
(3) \texttt{observe} returns RGB-D observations and camera calibration.
(4) \texttt{camera\_raw} provides a single camera view at native resolution.
(5) \texttt{query\_depth} estimates 3D geometry from depth measurements, including depth and height grids.
(6) \texttt{move\_to} moves the gripper to a target pose and reports the motion outcome.
}
\label{fig:supp-toolresp}
\end{figure*}

\noindent \textbf{Tool definitions.}
\ourmodel uses a unified interface for policy execution, monitoring, perception, direct control, and termination. The 13 tools are summarized in \cref{tab:supp-tools} and exposed through MCP, with typed arguments and natural-language descriptions. Tool definitions are instantiated from robot and policy specifications, including camera configurations, gripper limits, joint dimensions, policy execution limits, and available control capabilities. \Cref{fig:supp-tooldefs} reproduces four representative definitions. On fixed-base platforms, \texttt{navigate\_to} is unavailable, reducing the interface to 12 tools.

\noindent \textbf{Design principles.}
The interface is designed to be realistic, general, and efficient. Every tool relies only on signals a physical robot can measure (RGB-D images, calibration, proprioception, and gripper state), with no access to simulator state or task success, and the same tools serve both benchmarks, the real robot, four VLA policies, and five agent models. Responses are compact, with low-resolution images by default and a single summary image per policy call, so tool execution outside policy rollouts accounts for only 14\% of episode time (\cref{tab:ablations-time}).

\noindent \textbf{Tool conventions.}
All poses and 3D points use a shared world frame across perception and control tools, allowing depth measurements to directly inform motion targets. Motion tools report execution outcomes, robot states, and current RGB observations, while depth images are provided through \texttt{observe} and a single view at higher resolution through \texttt{camera\_raw} (see \cref{fig:supp-toolresp}(3) and (4)). Observations include frame identifiers and camera calibration. Measured world coordinates remain applicable across robot motions provided the corresponding scene geometry is unchanged. Tools provide no task success feedback, and \texttt{end\_episode} only confirms termination.

\noindent \textbf{Representative tool responses.}
\Cref{fig:supp-toolresp} illustrates six tool calls from RoboCasa365 episodes, showing policy execution feedback, visual summaries, RGB-D observations, depth-based spatial grounding, and direct-control outcomes.

\noindent \textbf{Depth queries.}
\texttt{query\_depth} supports pixel and region queries using native depth measurements and can reference any of the eight most recent frames. Pixel queries return the median valid depth within a $5\times5$ neighborhood, converted to a 3D point. Region queries identify the nearest surface using a depth-gap threshold of 3\,cm and report its center, extent, fitted plane, and position relative to the fingertips, together with depth and height grids. These measurements support sensor-grounded direct control (\cref{fig:supp-toolresp}(5)).

\begin{table*}[t]
\caption{\textbf{Tool interface of \ourmodel.}
Tools are grouped by functionality, with their arguments and responses shown for RoboCasa365. Bracketed arguments are optional. 
The \texttt{navigate\_to} tool is available only on RoboCasa365, as the other platforms use fixed-base robots.
}
\label{tab:supp-tools}
\centering
\footnotesize
\begin{tabularx}{\textwidth}{@{}l>{\raggedright\arraybackslash}p{0.21\textwidth}>{\raggedright\arraybackslash}X@{}}
\toprule
Tool & Arguments & Effect and response \\
\midrule
\multicolumn{3}{@{}l}{\emph{Policy execution}} \\
\texttt{run\_policy} & \texttt{instruction}, [\texttt{steps}] & Executes the VLA with the provided instruction until motion stagnates or the step budget is reached. Returns the steps run, the stopping condition, the gripper events, the robot state, and the camera images. \\
\midrule
\multicolumn{3}{@{}l}{\emph{Monitoring}} \\
\texttt{check\_policy} & [\texttt{columns}] & Returns the visual summary of the last policy call: one image with a row per camera and 6 to 12 columns (default 8) of labeled moments in time order. \\
\midrule
\multicolumn{3}{@{}l}{\emph{Perception}} \\
\texttt{observe} & [\texttt{views}] & Returns, for each requested camera, the RGB image, the aligned depth image, and the calibration. \\
\texttt{camera\_views} & -- & Returns the RGB image of every camera, without depth. \\
\texttt{camera\_raw} & \texttt{view} & Returns one camera at its native resolution, without depth. \\
\texttt{query\_depth} & \texttt{view}, \texttt{u}, \texttt{v} or \texttt{box}, [\texttt{cells}], [\texttt{frame\_id}] & Returns world-frame geometry from depth measurements: a 3D point at a pixel or a region-based surface estimate with depth and height grids. \\
\texttt{get\_proprio} & -- & Returns the fingertip position and orientation, the gripper command and measured finger width, the joint angles with any joint at its limit, and the base pose. \\
\midrule
\multicolumn{3}{@{}l}{\emph{Direct control}} \\
\texttt{move\_to} & [\texttt{x}], [\texttt{y}], [\texttt{z}], [\texttt{roll}], [\texttt{pitch}], [\texttt{yaw}] & Moves the fingertip midpoint to an absolute world-frame pose; omitted arguments keep their value. Returns how the move ended (reached, contact, joint limit, or no progress), whether a held object slipped out, the pose reached, the remaining error, and the camera images. \\
\texttt{set\_gripper} & \texttt{state} & Opens or closes the gripper. Returns whether the fingers closed on something, with the width, or on nothing, and the camera images. \\
\texttt{navigate\_to} & [\texttt{x}], [\texttt{y}], [\texttt{yaw}] & Drives the mobile base to an absolute world-frame pose. Returns whether the goal was reached or the drive was blocked, the remaining error, and the camera images. \\
\texttt{check\_reach} & pose, [base pose] & Checks kinematic reachability of a target pose within joint limits and estimates a required base shift when applicable. Does not execute motion or check collisions. \\
\texttt{stow\_arm} & \texttt{pose}, [\texttt{look}] & Moves the arm to a predefined configuration, such as \emph{home} or \emph{clear} (out of the camera views). \\
\midrule
\multicolumn{3}{@{}l}{\emph{Termination}} \\
\texttt{end\_episode} & -- & Ends the episode. Returns a confirmation only. \\
\bottomrule
\end{tabularx}
\end{table*}

\subsection{Policy Execution and Monitoring}
\label{sec:supp-monitoring}

\noindent \textbf{Policies.}
On RoboCasa365, we use the released XiaomiRobotics/Xiaomi-Robotics-1-RoboCasa365 checkpoint~\cite{team2026xiaomi} as our default policy. We additionally evaluate RLWRLD/RLDX-1-FT-RC365~\cite{kim2026rldx} and the official RoboCasa365 checkpoints of GR00T N1.5~\cite{gr00tn1_2025} and $\pi_{0.5}$~\cite{physicalintelligence2025pi05}. All checkpoints are used without further training. On RoboVoLo, we use the released $\pi_{0.5}$ DROID joint-position checkpoint, following the benchmark's baseline configuration. Each policy follows its authors' inference configuration. The real-robot policy is described in \cref{sec:supp-real-policy}.

\noindent \textbf{Step budgets and stopping conditions.}
The agent specifies the step budget of each policy call, rounded up to complete action chunks. The maximum is 448 steps on RoboCasa365 and RoboVoLo, and 450 on the real robot, with these limits used by default. On RoboCasa365, 448 steps correspond to 22.4\,s at 20\,Hz and approximate the benchmark's 450-step median atomic-task horizon. On RoboVoLo, 448 steps correspond to 29.9\,s at 15\,Hz. Calls terminate earlier when motion stagnates: on RoboCasa365, two consecutive chunks (32 steps) with fingertip and base displacement below 1\,cm, rotation below 2$^\circ$, and gripper-width change below 0.5\,mm. RoboVoLo applies the same criterion over four 8-step chunks. On the real robot, termination requires two consecutive queries with joint motion below 2$^\circ$ and gripper change below 5\% of its range. Ongoing gripper motion is completed before returning the result. Repeated calls with the same instruction to continue the current policy execution preserve the policy's observation history; otherwise, the history is reset. Policy execution never terminates based on external task success feedback.

\noindent \textbf{Gripper events.}
We infer gripper events from finger encoders using predefined thresholds. A closing gripper stopping above 5\,mm is labeled \emph{closed on something}, whereas closure to 5\,mm or less is labeled \emph{closed on nothing}. A transition between these states under an unchanged closing command is labeled \emph{slipped out}, and opening commands are reported as \emph{opened}. Events are detected after gripper motion settles and reported with their execution steps and measured widths (\cref{fig:supp-toolresp}(1)). These heuristic labels provide execution feedback but do not directly establish grasp success. Events do not interrupt policy execution. The same rules apply to gripper feedback from \texttt{set\_gripper} and slip detection in \texttt{move\_to}.

\noindent \textbf{Contact feedback.}
In simulation, we detect contact-related motion failures using net forces on the hand and arm links relative to their values at command initiation. A motion stopping short of its target is classified as \emph{in contact} when force increases by at least 5\,N over its final five steps; for an empty gripper, an absolute force of 5\,N is sufficient. Otherwise, termination is attributed to a \emph{joint limit} when a joint is within 0.05\,rad of its bound, or to \emph{no progress}. The agent receives only the diagnostic category and contact location, not the measured forces. The same rules apply to policy execution. On the real robot, contact measurements are unavailable, and motions report \emph{reached} or \emph{no progress}.

\noindent \textbf{Visual summaries.}
\texttt{check\_policy} summarizes camera observations recorded during the latest policy call in a compact temporal grid (\cref{fig:supp-toolresp}(2)). Each row corresponds to a camera and each column to an execution step, with 8 columns by default (6--12 configurable). Initial and final observations are always included, followed by gripper-event frames, prioritizing the most recent events when necessary. Remaining columns are sampled uniformly across the intervals between selected steps. Step indices and gripper events are annotated, and shorter calls may produce fewer columns. This event-aware sampling preserves manipulation-relevant transitions, such as grasps, releases, and slips, that uniform sampling may miss, providing evidence for both progress assessment and failure diagnosis in a compact representation.

\subsection{Intervention}

\noindent \textbf{Policy retries.}
A retry invokes the policy with the same instruction from the current scene state, without resetting the environment. If execution stops at a joint limit, the agent first returns the arm to its home configuration using \texttt{stow\_arm}. Retries are distinguished from continuation calls, which extend execution when the policy is still progressing. Retry limits are specified in the agent instructions (\cref{sec:supp-agent}). On the real robot, the policy receives the full task instruction; after unsuccessful retries, the agent uses direct control to complete the remaining actions.

\noindent \textbf{Direct control.}
The agent uses \texttt{move\_to} for closed-loop end-effector control, implemented through operational-space control on RoboCasa365 and incremental inverse kinematics on RoboVoLo. Motions terminate upon reaching the target or when progress stops (\cref{fig:supp-toolresp}(6)). On RoboCasa365, \texttt{navigate\_to} controls the mobile base. Across all platforms, \texttt{set\_gripper} opens or closes the gripper, \texttt{stow\_arm} moves the arm to a predefined configuration, and \texttt{check\_reach} evaluates kinematic reachability without moving the robot. In simulation, direct control has no collision avoidance; the agent selects intermediate poses and uses contact feedback to adjust execution. On the real robot, the same interface uses collision-aware motion planning, with independent safety checks and operator approval required for each motion (\cref{sec:supp-real-planner}). After completing and verifying a failed subtask, the agent delegates subsequent subtasks back to the policy.

\subsection{Reproducibility}
\label{sec:supp-repro}

\noindent \textbf{Agent runtime.}
We run Claude Code (version 2.1) in non-interactive mode, using \texttt{claude-opus-5-5}~\cite{anthropic2026claude} on RoboCasa365 and the real robot, and \texttt{claude-opus-4-6} on RoboVoLo. System-level instructions are appended to the default system prompt, with no additional user or project settings. All built-in tools are disabled, restricting the agent to our tool interface. Each episode uses a fresh session, limited to 500 turns and 120 minutes (20 minutes on the real robot). Agent inference cost is the list-price cost reported by Claude Code at session termination, covering all input, cache, and output tokens, thinking tokens included.

\begin{figure}[t]
  \centering
  \includegraphics[width=\linewidth]{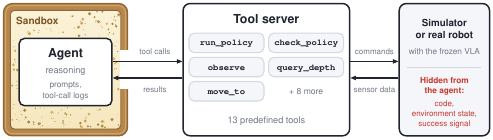}
  \caption{\textbf{Sandboxed evaluation setting.} The agent runs in a sandbox and reaches the simulator or real robot only through a tool server that exposes 13 predefined tools. Simulator code, environment state, and the success signal remain hidden from the agent.}
  \label{fig:supp-sandbox}
\end{figure}

\noindent \textbf{Sandboxed setting.}
\Cref{fig:supp-sandbox} summarizes our setting, which rests on three choices. \emph{Sandboxed agent:} the agent runs in a container and interacts with the environment only through a tool server, with access only to the tool interface, its prompt files, and tool-call logs. The simulator, benchmark code, environment state, success predicate, and episode recordings are inaccessible. We verify isolation before each episode, and the same isolation applies on the real robot. \emph{Predefined tools:} the agent cannot execute code of its own; it acts only through 13 tools that run predefined code and are designed to be efficient, with compact responses. \emph{Comparability:} the environment and the tool set are controlled, which allows a fair comparison across agents.

\noindent\textbf{Hardware.}
Agent inference runs remotely, while simulation and VLA inference
run locally. Hardware varies with simulator compatibility.
RoboCasa365 uses CPU simulation with software rendering and an
AMD MI250X GPU (64\,GB) for VLA inference. RoboVoLo runs Isaac Sim
and the VLA on an NVIDIA Quadro RTX 8000 GPU with two concurrent
episodes. Real-robot VLA inference uses an NVIDIA Tesla V100 GPU
(32\,GB).

\begin{table*}[t]
    \caption{\textbf{Extended ablation results on RoboCasa365.}
    Success rates across task categories and execution efficiency over 150 matched task--seed pairs. Time to success is averaged over successful episodes, while episode duration, agent inference cost, and output tokens are averaged over all episodes. Cost per success is the total inference cost divided by the number of successful episodes.
    }
  \label{tab:ablations-full}
  \centering
  \small
  \resizebox{0.9\textwidth}{!}{%
  \begin{tabular}{@{}lccccccccc@{}}
    \toprule
    & \multicolumn{4}{c}{\textbf{Success (\%) $\uparrow$}} & \multicolumn{5}{c}{\textbf{Efficiency $\downarrow$}} \\
    \cmidrule(lr){2-5} \cmidrule(l){6-10}
    & & & & & \multicolumn{2}{c}{Time (min)} & \multicolumn{2}{c}{Cost (\$)} & Tokens (K) \\
    \cmidrule(lr){6-7} \cmidrule(lr){8-9}
    Method & Atomic & Seen & Unseen & Overall & to success & per episode & per episode & per success & per episode \\
    \midrule
    \textbf{\ourmodel (Ours)} & 84.0 & 76.0 & 80.0 & 80.0 & 7.7 & 11.2 & 2.16 & 2.70 & 22.7 \\
    \quad w/o Policy (agent alone) & 64.0 & 56.0 & 84.0 & 68.0 & 9.2 & 10.9 & 3.35 & 4.92 & 38.6 \\
    \quad w/o Policy (basic tools) & 66.0 & 54.0 & 70.0 & 63.3 & 16.9 & 24.6 & 7.75 & 12.24 & 92.5 \\
    \quad w/o Direct Control & 78.0 & 40.0 & 38.0 & 52.0 & 6.8 & 12.3 & 0.31 & 0.59 & 3.5 \\
    \quad w/o Visual Verification & 88.0 & 72.0 & 64.0 & 74.7 & 7.1 & 10.0 & 1.19 & 1.59 & 13.5 \\
    \quad w/o Structured Feedback & 86.0 & 66.0 & 80.0 & 77.3 & 9.2 & 11.9 & 2.04 & 2.64 & 23.3 \\
    \quad w/o Depth Queries & 80.0 & 68.0 & 80.0 & 76.0 & 9.4 & 12.9 & 2.46 & 3.24 & 27.9 \\
    \quad w/ Oracle Success Signal & 100.0 & 82.0 & 98.0 & 93.3 & 10.6 & 11.1 & 2.00 & 2.14 & 22.1 \\
    \midrule
    Policy alone & 68.0 & 36.0 & 20.0 & 41.3 & -- & 3.4 & -- & -- & -- \\
    \quad + up to 2 retries & 74.0 & 44.0 & 42.0 & 53.3 & -- & 8.3 & -- & -- & -- \\
    \bottomrule
  \end{tabular}}
\end{table*}

\section{Extended Ablation Studies}
\label{sec:supp-ablations}

\noindent \textbf{Setup.}
Each component ablation modifies one element of \ourmodel, with the corresponding agent instructions adapted accordingly. All configurations are evaluated on the same 150 task--seed pairs (5 atomic, 5 seen composite, and 5 unseen composite tasks, with 10 trials each). The 15 tasks are balanced across the three task categories and span navigation, fixture interaction, pick-and-place, and multi-step composite tasks. \emph{w/o Direct Control} removes the direct-control tools, leaving policy execution as the only means of manipulating the robot. \emph{w/o Visual Verification} removes \texttt{check\_policy}. \emph{w/o Structured Feedback} retains camera observations but removes execution steps, stopping conditions, gripper events, and proprioceptive feedback from policy reports. \emph{w/o Depth Queries} removes \texttt{query\_depth}. The policy-only and agent-only baselines are detailed in \cref{sec:supp-abl-agent-alone}, and privileged success feedback in \cref{sec:supp-abl-oracle}.

\noindent \textbf{Overview.}
\Cref{tab:ablations-full} reports per-category success, time to first success, and inference cost per successful episode. The largest differences arise from policy integration, direct control, and privileged success feedback. Compared with \ourmodel, agent-only execution reduces overall success by 12.0 percentage points while increasing inference cost by \$1.19 per episode. Restricting the agent to basic tools further reduces success to 63.3\%, at 3.6$\times$ the inference cost. Removing direct control decreases success by 28.0 points, whereas oracle success feedback increases it by 13.3 points at comparable cost and duration. Visual verification introduces a success--cost trade-off: removing \texttt{check\_policy} reduces inference cost by \$0.97 per episode but lowers composite success from 78.0\% to 68.0\%. The loss concentrates on unseen composite tasks (80.0\% to 64.0\%), where the policy alone fails most often (20.0\% success) and inspecting its execution matters most. Removing structured feedback or depth queries yields smaller overall success reductions of 2.7 and 4.0 points, respectively. No component ablation matches the full system's overall success. These results support the integration of learned policy execution, execution monitoring, and targeted intervention in \ourmodel.

\noindent \textbf{Intervention.}
Direct control has the largest impact on composite tasks. Without it, atomic success decreases from 84.0\% to 78.0\%, while seen and unseen composite success drops from 76.0\% to 40.0\% and from 80.0\% to 38.0\%, respectively.

\noindent \textbf{Uncertainty.}
We estimate uncertainty for three primary comparisons using 20{,}000 paired bootstrap samples, resampling seeds within each of the 15 tasks. The reference is the per-episode mean of three \ourmodel runs (80.2\% overall), rather than the single run reported in \cref{tab:ablations-full}. Relative to this reference, overall success decreases by 12.2 percentage points for the full-toolset agent alone (95\% CI: $[-19.1,-5.6]$), 16.9 points for the basic-tools agent ($[-24.0,-9.6]$), and 28.2 points without direct control ($[-34.7,-21.8]$). These intervals are conditional on the selected 15 tasks.

\subsection{Cost and Execution Time}
\label{sec:supp-abl-cost}

\Cref{tab:ablations-full} reports time and cost per variant, and \cref{tab:ablations-time} breaks down episode time. An episode of \ourmodel takes 11.2 minutes on average, with 41\% spent on agent inference and 58\% on tool execution, mostly policy rollouts (44\%). Without the policy, time shifts to inference (74--77\%) and cost rises accordingly (\cref{sec:supp-abl-agent-alone}). Without direct control, the agent only dispatches policy calls: 92\% of the time goes to policy rollouts at \$0.31 per episode, but with the lowest success of all agent variants. Removing visual verification reduces inference cost but also lowers composite task success. The oracle success signal leaves the mean episode time unchanged (11.1 minutes); we analyze it in \cref{sec:supp-abl-oracle}.

\begin{table}[t]
\caption{\textbf{Execution-time breakdown on RoboCasa365.}
Mean episode duration, fraction of time spent on agent inference and tool execution, and mean tool calls across 150 episodes per configuration. Policy execution is included in tool time; the remaining time is bookkeeping.}
  \label{tab:ablations-time}
  \centering
  \footnotesize
  \setlength{\tabcolsep}{2pt}%
  \begin{tabular*}{\columnwidth}{@{\extracolsep{\fill}}lccccc@{}}
    \toprule
    & Episode & \multicolumn{3}{c}{Share of time (\%)} & Calls \\
    \cmidrule(lr){3-5}
    Method & (min) & Inference & Tools & Policy & \\
    \midrule
    \textbf{\ourmodel (Ours)} & 11.2 & 41 & 58 & 44 & 60.9 \\
    w/o Policy (agent alone) & 10.9 & 74 & 25 & -- & 104.8 \\
    w/o Policy (basic tools) & 24.6 & 77 & 22 & -- & 148.6 \\
    w/o Direct Control & 12.3 & 7 & 92 & 92 & 14.3 \\
    w/o Visual Verification & 10.0 & 29 & 70 & 59 & 43.0 \\
    w/o Structured Feedback & 11.9 & 41 & 58 & 46 & 62.1 \\
    w/o Depth Queries & 12.9 & 44 & 55 & 42 & 52.6 \\
    w/ Oracle Success Signal & 11.1 & 42 & 58 & 43 & 58.5 \\
    \bottomrule
  \end{tabular*}
\end{table}

\subsection{Policy-Only and Agent-Only Baselines}
\label{sec:supp-abl-agent-alone}

\noindent \textbf{Baseline configurations.}
We compare \ourmodel with three baselines. \emph{Policy alone} executes the frozen Xiaomi-Robotics-1 policy with the task instruction, without agent guidance or recovery. \emph{w/o Policy (agent alone)} removes policy execution while retaining all of \ourmodel's perception and direct-control tools, including depth queries and reachability checks. \emph{w/o Policy (basic tools)} restricts the agent to basic observation, proprioception, relative motion, and gripper control, adapted from RoboARCade~\cite{sharma2026roboarcade}, without metric depth queries or explicit guidance for task decomposition and recovery. Both agent-only variants follow the same evaluation protocol as \ourmodel.

\begin{figure}[t]
  \centering
  \includegraphics[width=\linewidth]{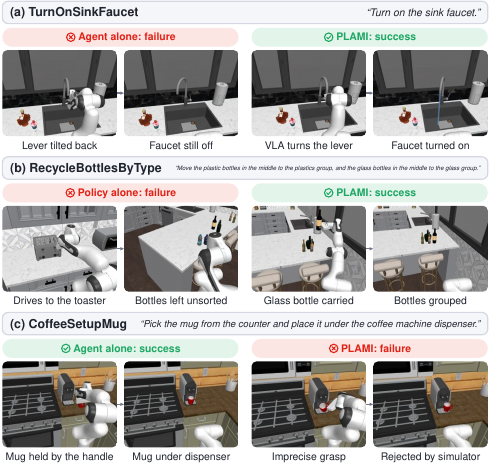}
    \caption{\textbf{Example episodes comparing \ourmodel with policy-only and agent-only baselines.}
    (a) The agent alone fails to activate the faucet, while \ourmodel succeeds.
    (b) The policy alone leaves the bottles unsorted, while \ourmodel completes the task.
    (c) The agent alone succeeds, while \ourmodel places the mug under the dispenser but fails the simulator's placement check.
    }
  \label{fig:supp-sim-baselines}
\end{figure}

\noindent \textbf{Task performance.}
\Cref{tab:agent-alone-tasks} compares \ourmodel with policy-only and agent-only execution across the 15 ablation tasks. Agent-only control can handle manipulations that challenge the frozen policy, while pretrained VLAs efficiently execute learned skills. By combining these capabilities, \ourmodel achieves higher overall success than agent-only control (80.0\% vs. 68.0\%). The policy alone fails on tasks such as \emph{RecycleBottlesByType} (0 of 10 in a single attempt, against 9 of 10 for \ourmodel; \cref{fig:supp-sim-baselines}b). The benefits are particularly pronounced for fixture interactions and multi-step procedures: on \emph{TurnOnSinkFaucet}, \emph{TurnOnMicrowave}, \emph{RinseSinkBasin}, and \emph{PackIdenticalLunches}, \ourmodel succeeds in 33 of 40 trials, compared with 13 for the agent alone (\cref{fig:supp-sim-baselines}a). On unseen composites, where the policy is weakest (20.0\% alone), the agent alone performs comparably (84.0\% vs.\ 80.0\%), as both rely mainly on direct control. Conversely, agent-only control performs better on \emph{CoffeeSetupMug} (9 vs. 6 successes, \cref{fig:supp-sim-baselines}c), illustrating that learned policy execution is not always advantageous.

\noindent \textbf{Inference efficiency.}
This coordination also reduces inference overhead (\cref{tab:ablations-full}). Compared with the full-toolset agent alone, \ourmodel reduces inference cost from \$3.35 to \$2.16 per episode while improving success. This is accompanied by fewer tool calls (60.9 vs. 104.8 per episode) and a lower share of time spent on agent inference (41\% vs. 74\%), as policy rollouts account for 44\% of \ourmodel's episode time (\cref{tab:ablations-time}). Restricting the agent to basic observation and control tools is costlier still, with 2.2$\times$ longer episodes than \ourmodel.

\begin{table}[t]
    \caption{\textbf{Per-task results of \ourmodel and baselines.}
    Successful trials out of 10 for each of the 15 RoboCasa365 ablation tasks. Policy denotes Xiaomi-Robotics-1 alone; Basic and Alone denote the basic-tools and full-toolset agent-only baselines, respectively.}
  \label{tab:agent-alone-tasks}
  \centering
  \footnotesize
  \setlength{\tabcolsep}{3pt}%
  \begin{tabular*}{\columnwidth}{@{\extracolsep{\fill}}lcccc@{}}
    \toprule
    Task & Policy & Basic & Alone & \textbf{\ourmodel} \\
    \midrule
    \multicolumn{5}{@{}l}{\emph{Atomic}} \\
    TurnOffStove & 6 & 9 & 8 & 9 \\
    TurnOnMicrowave & 6 & 9 & 6 & 10 \\
    CoffeeSetupMug & 6 & 9 & 9 & 6 \\
    TurnOnSinkFaucet & 6 & 3 & 2 & 7 \\
    NavigateKitchen & 10 & 3 & 7 & 10 \\
    \midrule
    \multicolumn{5}{@{}l}{\emph{Seen composite}} \\
    PrepareCoffee & 2 & 5 & 9 & 8 \\
    PackIdenticalLunches & 3 & 2 & 2 & 9 \\
    DeliverStraw & 2 & 6 & 5 & 5 \\
    RinseSinkBasin & 4 & 4 & 3 & 7 \\
    SetUpCuttingStation & 7 & 10 & 9 & 9 \\
    \midrule
    \multicolumn{5}{@{}l}{\emph{Unseen composite}} \\
    RecycleBottlesByType & 0 & 7 & 9 & 9 \\
    PortionHotDogs & 1 & 9 & 10 & 8 \\
    BreadSelection & 2 & 10 & 9 & 8 \\
    CuttingToolSelection & 5 & 7 & 9 & 9 \\
    ArrangeTea & 2 & 2 & 5 & 6 \\
    \midrule
    Total (of 150) & 62 & 95 & 102 & \textbf{120} \\
    \bottomrule
  \end{tabular*}
\end{table}

\subsection{Oracle Success Feedback}
\label{sec:supp-abl-oracle}

\noindent \textbf{Experimental setup.}
\ourmodel determines task completion from robot-accessible observations, without simulator success feedback. In the \emph{w/ Oracle Success Signal} variant, the simulator's success predicate is monitored throughout execution, and the episode terminates automatically once it is satisfied. All other components remain unchanged. This comparison assesses the impact of privileged success feedback, as used in prior work~\cite{zhang2026harness,si2026fewer}.

\begin{figure}[t]
  \centering
  \includegraphics[width=\linewidth]{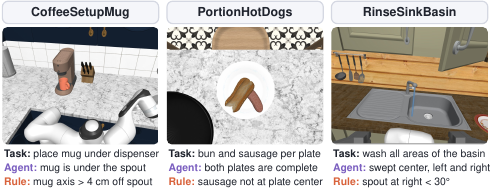}
    \caption{\textbf{Task completion assessment failures without privileged feedback.}
    Examples where \ourmodel judges a task complete, but the simulator's success predicate remains unsatisfied. (a) \emph{CoffeeSetupMug}: the mug is more than 4\,cm from the dispenser axis.
    (b) \emph{PortionHotDogs}: the sausage is not centered on the plate.
    (c) \emph{RinseSinkBasin}: the spout reaches only 25$^\circ$ to the right, below the required 30$^\circ$.
    Each panel shows the final observation, agent assessment, and unmet simulator success condition.
    }
  \label{fig:supp-sim-oracle}
\end{figure}

\noindent \textbf{Completion assessment.}
Oracle feedback increases overall success from 80.0\% to 93.3\% (\cref{tab:ablations-full}), recovering 27 episodes that \ourmodel fails while losing 7 previously successful episodes. In 24 of the 27 recovered episodes, \ourmodel ends the episode after judging the task complete or likely complete. In many of these, the final scene is consistent with the instruction, and the failure stems from the strictness of the simulator's success predicate rather than from the manipulation itself (\cref{fig:supp-sim-oracle}). For example, a mug standing under the dispenser is rejected for exceeding a 4\,cm tolerance, a sausage resting on its plate for not lying at the plate center, and a rinsed basin because the spout stops 5$^\circ$ short of the required 30$^\circ$. These criteria rely on exact thresholds or on execution history that robot observations do not reveal. Much of the gap to the oracle therefore reflects the benchmark's success definition rather than an inability to perform the task.

\noindent \textbf{Effect of privileged feedback.}
The oracle primarily enables continued execution when success has not yet been achieved. Among the 27 recovered episodes, the median time to first success is 14.4 minutes, with 16 succeeding after \ourmodel's original termination time. On the 113 episodes solved by both variants, oracle feedback reduces execution time by only 0.8 minutes on average. Overall inference cost and episode duration remain comparable, while cost per successful episode decreases from \$2.70 to \$2.14 due to the higher success rate.

\noindent \textbf{Remaining challenges.}
On RoboCasa365, the oracle variant still fails 10 episodes, primarily due to physically irrecoverable states in which objects slip and fall out of the reachable workspace during either policy execution or direct control. These failures cannot be resolved even with privileged success feedback. Overall, the gap to oracle performance largely reflects the simulator's strict success criteria and the difficulty of assessing task completion without privileged feedback, which is generally unavailable on physical robots, rather than limitations in task execution.

\subsection{Different VLA Policies}
\label{sec:supp-abl-policies}

\Cref{tab:agents} evaluates \ourmodel with four released RoboCasa365 policies, keeping Claude Opus 5.5, the tool interface, and agent instructions unchanged. Each frozen policy is evaluated alone and within \ourmodel on the same 150 task--seed pairs.

\noindent \textbf{Policy generalization.}
\ourmodel substantially improves success across all four VLAs: Xiaomi-Robotics-1 (41.3\% to 80.0\%), RLDX-1 (24.0\% to 66.7\%), GR00T N1.5 (8.7\% to 67.3\%), and $\pi_{0.5}$ (6.7\% to 76.0\%). These gains also extend to composite tasks, where standalone VLA success is particularly low (3.0--28.0\%). Notably, weaker standalone policies can still perform well within \ourmodel: $\pi_{0.5}$ achieves 80.0\% composite success despite its low standalone performance. With the three alternative policies, 85--91\% of composite successes involve direct control, highlighting the importance of agent intervention. Among them, $\pi_{0.5}$ yields the cleanest handover: 58\% of its composite policy calls terminate early when motion stagnates, compared with 23\% for RLDX-1 and 31\% for GR00T N1.5, which more often exhaust their step budgets.

\noindent \textbf{Adaptive intervention and efficiency.}
\ourmodel adapts its reliance on direct control to the underlying VLA. Compared with Xiaomi-Robotics-1, the three alternative policies require more direct-control motions (31--33 vs. 22) and agent turns (69--77 vs. 53), increasing inference cost from \$2.16 to \$2.60--\$3.02 per episode. Overall, \ourmodel compensates for weaker VLAs through increased agent intervention, achieving high task success at the cost of additional computation.

\begin{table}[t]
   \caption{\textbf{Agent and policy generalization on RoboCasa365.}
   Success rates and execution efficiency across different frozen VLA policies and agent configurations, evaluated on the same 150 task--seed pairs. Composite includes seen and unseen tasks. Time, agent inference cost, and output tokens are averaged per episode.}
  \label{tab:agents}
  \centering
  \small
  \setlength{\tabcolsep}{3pt}%
  \resizebox{\columnwidth}{!}{%
  \begin{tabular}{@{}llccccc@{}}
    \toprule
    & & \multicolumn{2}{c}{\textbf{Success (\%) $\uparrow$}} & \multicolumn{3}{c}{\textbf{Efficiency $\downarrow$}} \\
    \cmidrule(lr){3-4} \cmidrule(l){5-7}
    Agent & Policy & Composite & Overall & Time & Cost & Tokens \\
    & & & & (min) & (\$) & (K) \\
    \midrule
    -- & Xiaomi-Robotics-1 & 28.0 & 41.3 & -- & -- & -- \\
    Claude Opus 5.5 & Xiaomi-Robotics-1 & 78.0 & 80.0 & 11.2 & 2.16 & 22.7 \\
    -- & RLDX-1 & 12.0 & 24.0 & -- & -- & -- \\
    Claude Opus 5.5 & RLDX-1 & 62.0 & 66.7 & 16.4 & 2.75 & 30.8 \\
    -- & GR00T N1.5 & 6.0 & 8.7 & -- & -- & -- \\
    Claude Opus 5.5 & GR00T N1.5 & 65.0 & 67.3 & 11.5 & 3.02 & 33.0 \\
    -- & $\pi_{0.5}$ & 3.0 & 6.7 & -- & -- & -- \\
    Claude Opus 5.5 & $\pi_{0.5}$ & 80.0 & 76.0 & 15.3 & 2.60 & 28.8 \\
    \midrule
    Claude Fable 5.2 & Xiaomi-Robotics-1 & 84.0 & 86.7 & 14.5 & 1.81 & 41.1 \\
    Claude Opus 4.6 & Xiaomi-Robotics-1 & 46.0 & 58.7 & 44.3 & 13.46 & 72.0 \\
    GPT-6.2 Astra & Xiaomi-Robotics-1 & 77.0 & 79.3 & 7.7 & 1.24 & 4.1 \\
    Qwen3.8-27B & Xiaomi-Robotics-1 & 38.0 & 52.7 & 62.6 & -- & 12.9 \\
    \bottomrule
  \end{tabular}}
\end{table}

\subsection{Different Agents}
\label{sec:supp-abl-agents}

We evaluate \ourmodel with different agent models while keeping Xiaomi-Robotics-1, the robot tools, system-level instructions, and evaluation protocol unchanged (\cref{tab:agents}).

\noindent \textbf{Claude models.}
We further test Claude Fable 5.2 (\texttt{claude-fable-5-2}) and Claude Opus 4.6 (\texttt{claude-opus-4-6})~\cite{anthropic2026claude} using the same configuration as Claude Opus 5.5. Claude Fable 5.2 achieves the highest overall success (86.7\% vs. 80.0\% for Opus 5.5) at a lower inference cost (\$1.81 vs. \$2.16 per episode), owing to its lower API pricing. It also makes more depth and reachability queries, suggesting more active execution verification. In contrast, Claude Opus 4.6 achieves 58.7\% success, matching Opus 5.5 on atomic tasks (84.0\%) but performing worse on seen and unseen composites (52.0\% and 40.0\%). It requires more agent turns (117 vs. 53) and policy calls (11.0 vs. 3.8), increasing episode duration to 44.3 minutes. It also frequently continues acting after task completion: in 55\% of successful episodes, execution continues for more than five minutes after first success. Although Fable 5.2 performs better, its availability is more restricted; we therefore retain Opus 5.5 as our default agent.

\noindent \textbf{Codex agent.}
GPT-6.2 Astra (\texttt{gpt-6.2-astra})~\cite{openai2026gpt62} runs through Codex CLI in an isolated, read-only environment, connected to the same tool server through MCP. We disable unrelated built-in tools and provide the same system-level and compaction instructions. Inference cost is calculated from token usage at API list prices. GPT-6.2 Astra achieves 79.3\% overall success, comparable to Claude Opus 5.5 (80.0\%), while reducing inference cost (\$1.24 vs. \$2.16) and episode duration (7.7 minutes). It also requires fewer agent turns (40 vs. 53) and tool calls (47 vs. 61), although it occasionally terminates tasks prematurely.

\noindent \textbf{Open-weight agent.}
Qwen3.8-27B (\texttt{Qwen/Qwen3.8-27B}, bfloat16)~\cite{qwen38} runs locally through vLLM 0.26.0 on two AMD MI250X GPUs (64\,GB each), using a separate agent loop with four concurrent episodes, a sampling temperature of 0.7, and context compaction at 40{,}000 tokens. It retains the 16 most recent images and uses the same compaction instructions. Qwen3.8-27B achieves 52.7\% success, improving upon the frozen policy alone (41.3\%) and approaching the policy with retries (53.3\%). However, it struggles on unseen composites (26.0\% vs. 80.0\% with Claude Opus 5.5), and 57 of 150 episodes reach the time limit. It also frequently continues acting after task completion, for more than five minutes after first success in 51\% of successful episodes, highlighting difficulties in progress assessment and timely termination.

\noindent \textbf{Discussion.}
\ourmodel improves upon the frozen policy across all evaluated agents. Success increases with agent capability (58.7\%, 80.0\%, and 86.7\% for Claude Opus 4.6, Opus 5.5, and Fable 5.2), and GPT-6.2 Astra performs comparably (79.3\%), showing that the framework is not tied to a single model. Differences are most pronounced on composite tasks, highlighting the importance of progress monitoring, execution coordination, and timely termination.

\section{Additional Simulation Results}
\label{sec:supp-sim}

\subsection{Evaluation Protocol}
\label{sec:supp-sim-protocol}

\noindent \textbf{Setup.}
Tasks and trials per task are listed in \cref{tab:settings}. On RoboCasa365, trials use seeds 0--9 with a fixed hash seed to ensure identical scene initializations across our evaluated methods. On RoboVoLo, trials use seeds 0--2 across all released tasks (32 Common Sense, 30 Memory, 32 Complex References, and 32 World Knowledge), using the released task instructions.

\noindent \textbf{Success criterion.}
On both benchmarks, an episode counts as successful if the benchmark's success predicate holds at any simulation step. This signal is hidden from the agent and does not terminate execution; the agent independently decides when to call \texttt{end\_episode}. This first-achievement criterion is consistent with prior policy and agent evaluations on these benchmarks~\cite{nasiriany2026robocasa365,chen2026volo,zhang2026harness,chu2026openrua}. We adopt this criterion for comparability with prior work, leaving completion assessment and termination to the agent.

\begin{figure*}[t]
  \centering
  \includegraphics[width=\linewidth]{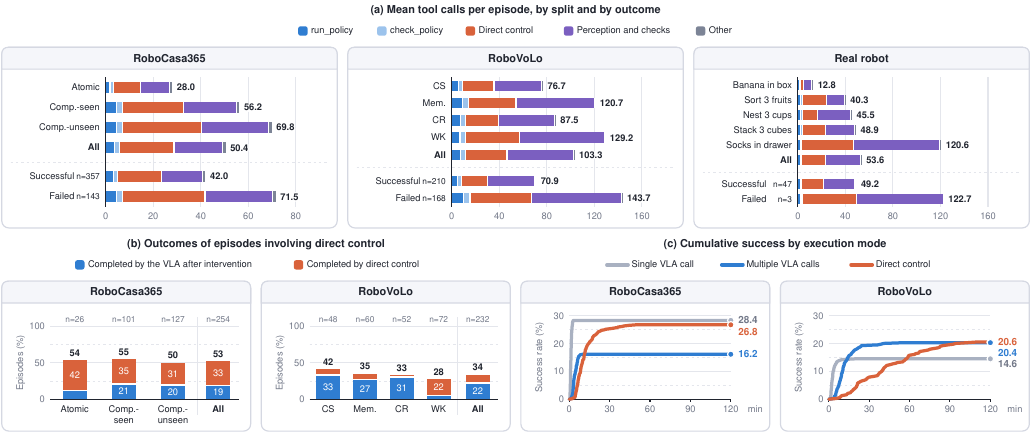}
    \caption{\textbf{Tool usage and execution modes.}
    (a) Mean tool calls per episode across three evaluation settings, grouped by task category and outcome. \emph{Direct control} includes agent-issued motion commands; $n$ denotes the number of episodes.
    (b) Outcomes of episodes involving direct control before task success: completion by a subsequent VLA call or completion through direct control. Percentages are relative to the $n$ episodes in each group.
    (c) Cumulative success rates by execution mode, expressed as percentages of all evaluated episodes. The curves are separate, and their final values sum to the overall success rate.
    }
  \label{fig:supp-toolstats}
\end{figure*}

\noindent \textbf{Episode limits.}
Episodes terminate when the agent calls \texttt{end\_episode}, reaches 500 agent turns, or exceeds a wall-clock limit, without a simulation-step horizon. We use a 120-minute limit rather than OpenRUA's 240 minutes to bound evaluation cost and limit excessively long executions. The limit includes agent inference and tool execution. Unlike a simulation-step budget, wall-clock time also accounts for agent reasoning, during which the simulator remains paused. On RoboCasa365, no episode reaches the time limit (maximum 101 minutes), and two reach the turn limit. On RoboVoLo, 92 of 378 episodes (24.3\%) reach the time limit, while none reaches the turn limit.

\subsection{Execution Statistics}
\label{sec:supp-sim-stats}

\noindent \textbf{Tool usage.}
\Cref{fig:supp-toolstats}a shows that tool usage generally increases with task complexity, from 28.0 calls per episode on atomic tasks to 69.8 on unseen composites in RoboCasa365, from 76.7 to 129.2 across RoboVoLo suites, and from 12.8 to 120.6 across real-world tasks. Perception and direct control account for 85--91\% of simulation tool calls, reflecting the additional effort required for monitoring and recovery. Unsuccessful episodes involve substantially more interactions than successful ones (71.5 vs. 42.0 calls on RoboCasa365; 143.7 vs. 70.9 on RoboVoLo).

\noindent \textbf{Direct-control outcomes.}
Direct control is used before task success in 50.8\% of RoboCasa365 episodes and 61.4\% of RoboVoLo episodes. Among these episodes, 52.8\% and 33.6\% succeed, respectively (\cref{fig:supp-toolstats}b). Notably, 36.6\% and 66.7\% of these successes are first achieved during subsequent VLA execution, demonstrating that direct control can restore conditions for learned policy execution rather than completing the task entirely through agent-driven control. On RoboCasa365, 29.8\% of episodes require no direct-control commands throughout execution and achieve 84.6\% success, compared with 65.8\% for episodes involving direct control.

\noindent \textbf{Success over time.}
\Cref{fig:supp-toolstats}c shows that VLA-only execution typically achieves success earlier, while direct control enables additional successes over longer horizons. On RoboCasa365, the median time to first success is 1.2 minutes with a single VLA call, 3.7 minutes with multiple calls, and 9.8 minutes with direct control. All VLA-only successes occur within 10 minutes, whereas intervention-assisted successes extend to 49.5 minutes. RoboVoLo exhibits a similar pattern at longer times (\cref{sec:supp-robovolo}).

\noindent \textbf{Comparison with the policy alone.}
Since both are evaluated on identical task initializations, we compare the policy alone and \ourmodel episode by episode on RoboCasa365. \ourmodel recovers 126 of the 231 episodes that the policy alone fails (54.5\%), 85 of them with direct control, with recovery rates of 50.0\%, 64.9\%, and 49.6\% on atomic, seen composite, and unseen composite tasks. Conversely, it retains 85.9\% of the 269 episodes that the policy alone solves: 97.9\% on atomic tasks but about 70\% on composites, as additional policy calls and interventions do not always preserve a successful execution.

\noindent \textbf{Execution time and cost.}
RoboCasa365 episodes average 9.9 minutes and \$1.77 in agent inference cost (\$2.47 per successful episode), with successful episodes reaching first success after 6.1 minutes on average (median 3.4). RoboVoLo episodes are longer and cost \$7.43 on average (\$13.37 per successful episode), with successful episodes reaching first success after about a third of the average episode duration. Unsuccessful episodes take longer than successful ones on both benchmarks (1.6$\times$ on RoboCasa365 and 2.2$\times$ on RoboVoLo), reflecting the additional time spent attempting recovery. Execution time is highly hardware dependent, as it includes simulation, rendering, and VLA inference on the available hardware (\cref{sec:supp-repro}) as well as remote agent inference. Absolute time and cost are therefore not directly comparable across benchmarks, which also differ in simulators, policies, agent models, and execution limits.

\subsection{RoboVoLo Analysis}
\label{sec:supp-robovolo}

\Cref{tab:robovolo-analysis} compares \ourmodel on RoboVoLo with the ablations reported for VoLoAgent~\cite{chen2026volo}. Both methods use the same frozen VLA and agent model, but differ in how they complement VLA execution. VoLoAgent provides two predefined action primitives, \texttt{grasp} and \texttt{place}, executed through inverse kinematics, whereas \ourmodel enables agent-driven direct control. VoLoAgent improves from 35.0\% success with VLA execution alone to 41.8\% with primitives. In \ourmodel, 20.6\% of episodes succeed with direct control and another 34.9\% through VLA calls alone, reaching 55.6\% overall. Unlike VoLoAgent's ablations, these categories describe successful episodes within the full system rather than separate configurations.

\begin{table}[t]
    \caption{\textbf{Contribution of VLA execution and complementary control on RoboVoLo.}
    Success rates (\%) across four task suites for VoLoAgent and \ourmodel. Results highlight the contributions of learned policy execution and additional manipulation capabilities. VoLoAgent ablation results are taken from~\cite{chen2026volo}.}
  \label{tab:robovolo-analysis}
  \centering
  \footnotesize
  \setlength{\tabcolsep}{3pt}%
  \begin{tabular*}{\columnwidth}{@{\extracolsep{\fill}}lccccc@{}}
    \toprule
    Method & CS & Mem. & CR & WK & Overall \\
    \midrule
    \multicolumn{6}{@{}l}{\emph{VoLoAgent~\cite{chen2026volo}}} \\
    \hspace{0.5em}Primitives only (no VLA) & 32.2 & 13.1 & 9.4 & 16.7 & 17.8 \\
    \hspace{0.5em}VLA only (no primitives) & 44.4 & 34.5 & 40.6 & 20.8 & 35.0 \\
    \hspace{0.5em}Full & 54.4 & 36.9 & 51.0 & 25.0 & 41.8 \\
    \midrule
    \multicolumn{6}{@{}l}{\emph{\ourmodel}} \\
    \hspace{0.5em}Solved with direct control & 20.8 & 23.3 & 17.7 & 20.8 & 20.6 \\
    \hspace{0.5em}Solved with VLA calls only & 47.9 & 28.9 & 42.7 & 19.8 & 34.9 \\
    \hspace{0.5em}Full & 68.8 & 52.2 & 60.4 & 40.6 & 55.6 \\
    \bottomrule
  \end{tabular*}
\end{table}

\noindent \textbf{Complementary control improves success.}
The share of episodes solved through VLA calls alone is nearly identical for VoLoAgent and \ourmodel (35.0\% and 34.9\%), suggesting similar effectiveness in steering the frozen VLA. The main difference lies in the complementary control capabilities: VoLoAgent's primitives improve success by 6.8 percentage points, whereas 20.6\% of all episodes in \ourmodel are solved with direct control. This contribution is consistent across suites (17.7--23.3\%) and particularly important on World Knowledge, where direct control accounts for approximately half of all successes.

\noindent \textbf{Direct control supports VLA execution.}
In 66.7\% of episodes solved with direct control, the success predicate first holds during a VLA call, while 65.4\% involve a grasp performed through direct control. This indicates that the agent often uses direct control to prepare or recover the scene before returning to the VLA, rather than replacing it entirely. World Knowledge differs: 80.0\% of these episodes are completed by direct control itself, as targets defined by drawings or equations are difficult to communicate through VLA instructions. Direct control is also used more frequently in challenging episodes: those without direct control (25.1\% of all episodes) achieve 85.3\% success, compared with 45.6\% when direct control is used.

\noindent \textbf{Efficiency and execution limits.}
Direct control improves success but increases execution time. Relative to successes achieved with a single VLA call, the median time to first success is about 4$\times$ longer with multiple VLA calls and about 16$\times$ longer when direct control is involved. Faster low-level control could therefore substantially reduce execution time. Additional VLA calls also indicate increasing task difficulty: episodes with at most two calls succeed in 83.2\% of cases, compared with 27.0\% for those requiring more than eight. Among unsuccessful episodes, 46.4\% reach the time limit, while the remainder terminate without satisfying the success predicate.

\noindent \textbf{Consistency across trials.}
Across the 126 tasks, 30.2\% succeed in all three trials, 19.8\% fail in all three, and 50.0\% succeed in one or two, yielding 80.2\% task coverage across trials. This highlights substantial execution variability, with many tasks solvable but not consistently completed. Performance also varies by suite: 53.1\% of Common Sense tasks succeed in all trials, whereas 31.3\% of World Knowledge tasks never succeed.

\subsection{Qualitative Results}
\label{sec:supp-sim-qualitative}

\begin{figure*}[t]
  \centering
  \includegraphics[width=\linewidth]{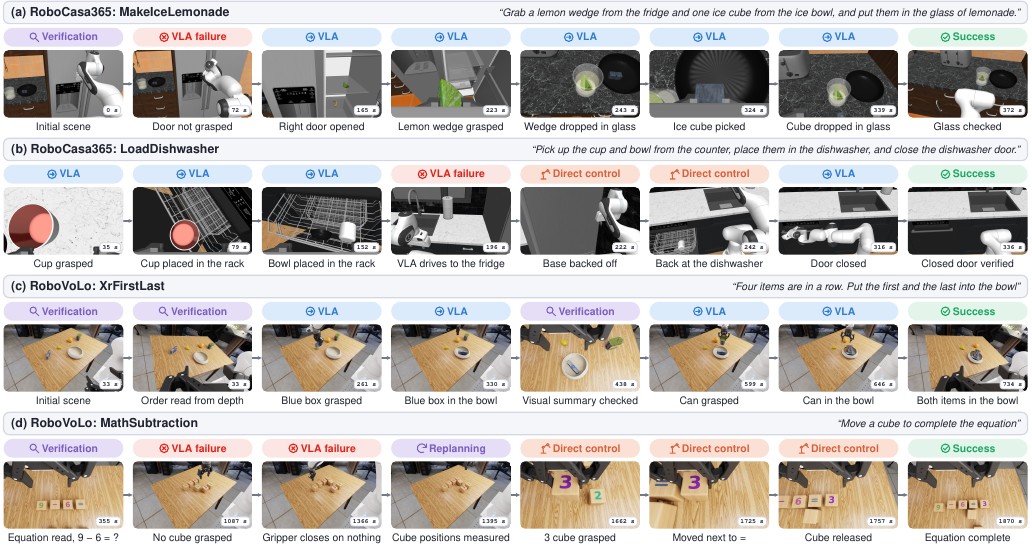}
\caption{\textbf{Successful simulation examples.}
(a) \emph{MakeIceLemonade}: the agent rephrases a failed instruction, enabling the VLA to complete the task.
(b) \emph{LoadDishwasher}: the agent repositions the base after the VLA moves toward the fridge, then resumes VLA execution to close the dishwasher.
(c) \emph{XrFirstLast}: the agent resolves references using depth measurements and delegates each placement to the VLA.
(d) \emph{MathSubtraction}: the agent solves the equation and places the correct cube through direct control after two failed VLA calls.
}
  \label{fig:supp-sim}

  \vspace{1.2em}
  \includegraphics[width=\linewidth]{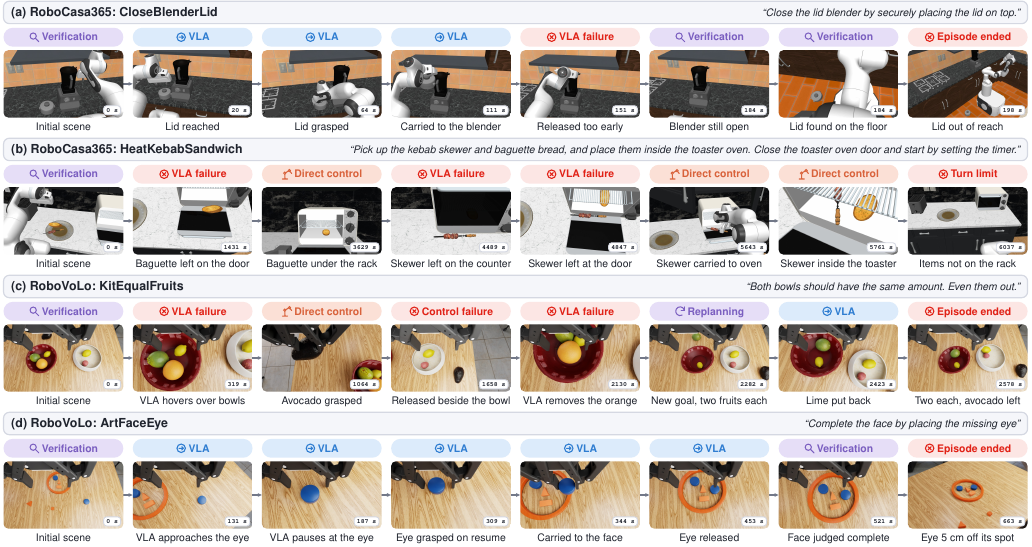}
\caption{\textbf{Unsuccessful simulation examples.}
(a) \emph{CloseBlenderLid}: the VLA drops the lid beyond the robot's reach.
(b) \emph{HeatKebabSandwich}: despite direct-control recovery, the items are below the oven rack at the turn limit.
(c) \emph{KitEqualFruits}: the agent balances both bowls at two fruits each, which the simulator rejects.
(d) \emph{ArtFaceEye}: the eye is placed beyond the tolerance, the agent declares completion.
}
  \label{fig:supp-sim-failures}
\end{figure*}

\noindent \textbf{Successful episodes.}
\Cref{fig:supp-sim} illustrates four successful episodes, two per benchmark, with timestamps including agent inference.
\emph{MakeIceLemonade} (RoboCasa365, unseen composite): the agent decomposes the task into VLA instructions and verifies their outcomes. After the VLA fails to open the fridge, the agent specifies the right door in a revised instruction, allowing the VLA to complete the remaining manipulations without direct control.
\emph{LoadDishwasher} (RoboCasa365, seen composite): after placing the cup and bowl, the VLA drives away and stops against the fridge. The agent repositions the mobile base through direct control and resumes VLA execution to close the dishwasher.
\emph{XrFirstLast} (RoboVoLo, Complex References): the agent determines the order of four objects using depth measurements and delegates their placement to the VLA through individual instructions.
\emph{MathSubtraction} (RoboVoLo, World Knowledge): the agent interprets $9-6$ and instructs the VLA to place the cube labeled 3. After two unsuccessful VLA calls, it completes the placement through depth-grounded direct control.
The first three episodes take 6--13 minutes, compared with 37 minutes for the last. These examples illustrate adaptive policy steering, recovery that enables continued VLA execution, and direct completion of subtasks beyond the policy's capabilities (\cref{sec:supp-sim-stats,sec:supp-robovolo}).

\noindent \textbf{Unsuccessful episodes.}
\Cref{fig:supp-sim-failures} illustrates four failure cases.
\emph{CloseBlenderLid} (RoboCasa365, atomic): the VLA releases the lid before it is seated, causing it to fall beyond the robot's reach. The agent verifies that recovery is infeasible and terminates the episode.
\emph{HeatKebabSandwich} (RoboCasa365, unseen composite): after repeated policy failures, the agent places the baguette and skewer inside the toaster oven through direct control, but below the rack rather than on it. The episode reaches the turn limit after 101 minutes.
\emph{KitEqualFruits} (RoboVoLo, Common Sense): the agent attempts to balance the fruit counts across two bowls. After unsuccessful placement attempts and scene disturbances, it leaves two fruits in each bowl, satisfying a plausible interpretation of the instruction but not the simulator's expected configuration.
\emph{ArtFaceEye} (RoboVoLo, World Knowledge): the VLA places the missing eye 5.1\,cm from its target, outside the simulator's 4\,cm tolerance, but the agent judges the face complete.
These examples highlight complementary limitations: physical execution and reachability in the first two cases, and task interpretation or completion assessment in the latter two (\cref{sec:supp-abl-oracle}). 

\clearpage

\section{Additional Real-World Results}
\label{sec:supp-real}

\begin{figure}[t]
  \centering
  \includegraphics[width=\linewidth]{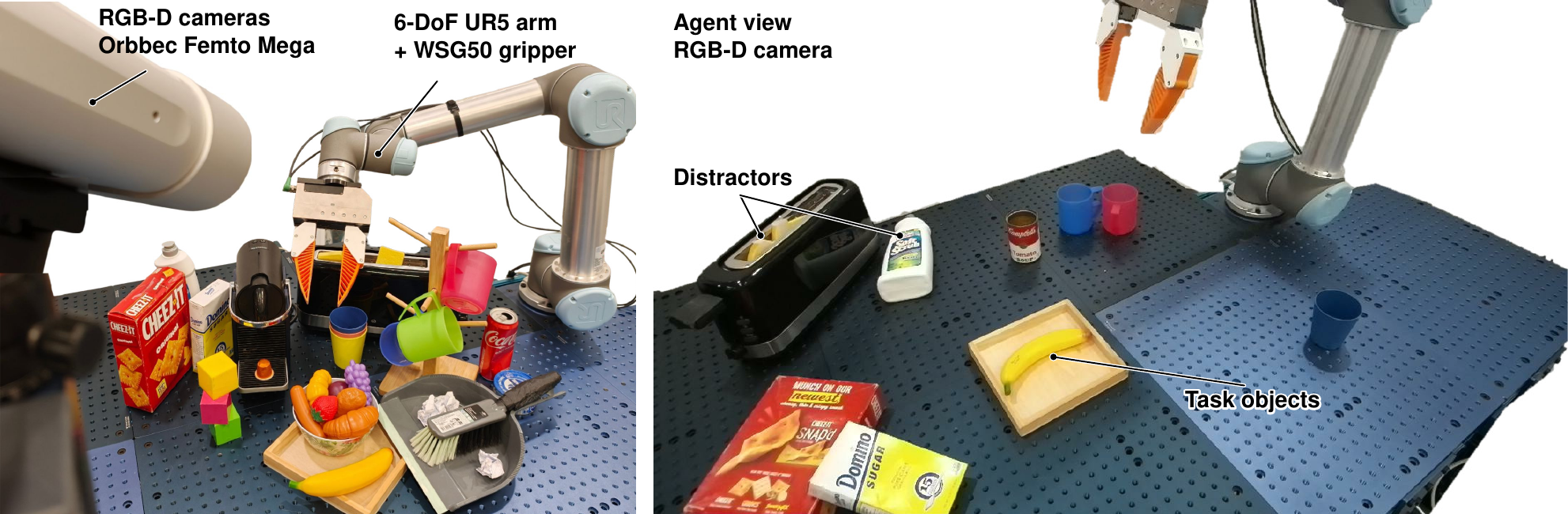}
  \caption{\textbf{Real-world experimental setup.} (a) Our 6-DoF UR5 robot equipped with a Weiss WSG50 gripper, operating in a tabletop manipulation environment observed by Orbbec Femto Mega RGB-D cameras. (b) The scene as observed by the agent through one of the cameras during a \textit{Place banana in box} trial, with distractor objects on the table. Backgrounds are removed for clarity.}
  \label{fig:supp-real-setup}
\end{figure}

\begin{table*}[t]

\caption{\textbf{Real-world task instructions and scoring criteria.}
Instructions for the five manipulation tasks, policy-alone execution limits (steps), and partial-credit scoring rules.}
  \label{tab:supp-real}
  \centering
  \footnotesize
  \begin{tabular}{@{}lp{7.2cm}rp{5.6cm}@{}}
    \toprule
    Task & Instruction & Steps & Partial credit \\
    \midrule
    Place banana in box & pick the banana and place it in the wooden box & 530 & grasp 0.5, placement 0.5 (0.25 if part of the banana rests outside the box) \\
    Sort 3 fruits & pick the purple grapes and place it in the yellow plate, then pick the yellow banana and place it in the pink plate, then pick the red strawberry and place it in the blue plate & 1,330 & $1/6$ per grasp and per placement; $-1/6$ for a wrong order \\
    Nest 3 cups & stack the pink cup into the yellow cup, then stack the blue cup into the pink cup & 1,187 & 0.25 per grasp and per placement of each moved cup; $-0.25$ for a wrong order \\
    Stack 3 cubes & stack the pink cube on the yellow cube, then stack the green cube on the pink cube & 1,013 & 0.25 per grasp and per placement of each moved cube; $-0.25$ for a wrong order \\
    Store socks in drawer & open the drawer in the middle and place the sock in it, then close the drawer & -- & opening the middle drawer 0.3, grasping the sock 0.2, placing it in the drawer 0.2, closing the drawer 0.3; half credit for the placement if the sock is not fully inside, and for the closing if the drawer is left ajar (front more than about 0.5\,cm out of line with the neighboring fronts) \\
    \bottomrule
  \end{tabular}
\end{table*}

\subsection{Setup}
\label{sec:supp-real-setup}

\Cref{fig:supp-real-setup} shows the physical setup, with embodiment details provided in \cref{sec:supp-framework}.

\noindent \textbf{Hardware and calibration.}
The UR5 operates over a $1\times1$\,m tabletop workspace, with the robot, gripper, and three RGB-D cameras mounted to the same table. Camera extrinsics are calibrated relative to the robot base, defining the shared world frame for perception and control. The VLA server communicates with the robot controller over a local network at 15\,Hz; compute hardware is in \cref{sec:supp-repro}.

\noindent \textbf{Trial procedure.}
For each trial, the operator randomizes object placements and distractors (\cref{fig:supp-real-setup}b). The agent executes autonomously until termination or the 20-minute limit, with human involvement restricted to motion approval and emergency stopping (\cref{sec:supp-real-planner}). Robot states, observations, and tool interactions are logged, and task completion is evaluated by a human according to \cref{tab:supp-real}.

\subsection{Policy Fine-Tuning and Data Collection}
\label{sec:supp-real-policy}

\noindent \textbf{Fine-tuning.} We fine-tune the pretrained $\pi_{0.5}$ checkpoint~\cite{physicalintelligence2025pi05} jointly on the four seen tasks for 3,000 optimizer steps with a global batch of 360 samples and a learning rate of $5\times10^{-5}$, held constant after warmup. Only the last four blocks of the vision encoder are trained, and the backbone is trained at $0.1\times$ the learning rate of the action expert. The action chunk has 50 steps (3.3\,s at 15\,Hz), fixed by pretraining, and the policy conditions on the current RGB observation and the 7-D absolute joint state (six arm joints and the gripper), without observation history. Its actions are 7-D absolute joint targets. The fine-tuning data consist of 50 teleoperated demonstrations per task, collected with a Meta Quest controller.

\subsection{Tasks and Scoring}
\label{sec:supp-real-tasks}

\Cref{tab:supp-real} summarizes the five tasks, policy instructions, policy-alone execution limits, and scoring criteria. Full success requires completing all steps in the specified order, while partial credit reflects completed steps. Trials reaching the 20-minute limit are scored based on progress up to termination. \Cref{tab:supp-real-trials} reports per-trial scores for the frozen policy and \ourmodel.

\begin{table}[t]
\caption{\textbf{Per-trial real-world results.}
Partial-credit scores across 10 trials per task for the frozen $\pi_{0.5}$ policy and \ourmodel. Underlined scores indicate \ourmodel trials completed without direct control. $^\dagger$The policy produces no motion on the unseen task.}
  \label{tab:supp-real-trials}
  \centering
  \footnotesize
  \setlength{\tabcolsep}{2.5pt}%
  \renewcommand{\arraystretch}{0.89}
  \setlength{\aboverulesep}{0.3ex}\setlength{\belowrulesep}{0.5ex}
  \resizebox{\columnwidth}{!}{%
  \begin{tabular}{@{}lccccccccccc@{}}
    \toprule
    Method & 1 & 2 & 3 & 4 & 5 & 6 & 7 & 8 & 9 & 10 & Mean \\
    \midrule
    \multicolumn{12}{@{}l}{\emph{Place banana in box}} \\
    $\pi_{0.5}$ & 0 & 0.75 & 0 & 0 & 1 & 0 & 1 & 0 & 0 & 0 & 0.275 \\
    \ourmodel & \underline{1} & \underline{1} & \underline{1} & \underline{1} & \underline{1} & \underline{1} & \underline{1} & \underline{1} & 1 & 1 & 1.000 \\
    \midrule
    \multicolumn{12}{@{}l}{\emph{Sort 3 fruits}} \\
    $\pi_{0.5}$ & 0.67 & 0.33 & 1 & 1 & 0.67 & 0.17 & 0.33 & 0.17 & 0.33 & 0.67 & 0.533 \\
    \ourmodel & \underline{1} & \underline{1} & 1 & 1 & 1 & 1 & 1 & 1 & 1 & 1 & 1.000 \\
    \midrule
    \multicolumn{12}{@{}l}{\emph{Nest 3 cups}} \\
    $\pi_{0.5}$ & 0 & 0.5 & 0.5 & 0.75 & 0.75 & 1 & 0.5 & 0.75 & 0 & 1 & 0.575 \\
    \ourmodel & \underline{1} & 1 & \underline{1} & 1 & 1 & \underline{1} & \underline{1} & \underline{1} & 1 & 0.75 & 0.975 \\
    \midrule
    \multicolumn{12}{@{}l}{\emph{Stack 3 cubes}} \\
    $\pi_{0.5}$ & 0 & 0.25 & 0.75 & 0.5 & 0 & 0.75 & 0.25 & 0 & 0.5 & 0.5 & 0.350 \\
    \ourmodel & 1 & 1 & 1 & 1 & 1 & 1 & 1 & 1 & 1 & 1 & 1.000 \\
    \midrule
    \multicolumn{12}{@{}l}{\emph{Store socks in drawer}} \\
    $\pi_{0.5}$$^\dagger$ & 0 & 0 & 0 & 0 & 0 & 0 & 0 & 0 & 0 & 0 & 0.000 \\
    \ourmodel & 1 & 1 & 1 & 1 & 0.7 & 0.85 & 1 & 1 & 1 & 1 & 0.955 \\
    \bottomrule
  \end{tabular}}
\end{table}

\subsection{Motion Planning and Operator Approval}
\label{sec:supp-real-planner}

On the real robot, direct-control motions are planned in joint space using the measured robot state and a collision model of the arm, gripper, and table derived from the robot's URDF. Before execution, an independent safety check validates joint position, velocity, and acceleration limits, workspace bounds, and collision clearance (6\,mm for self-collision and 12--25\,mm for the table). Objects on the table are not included in the collision model. Each validated trajectory requires human approval before execution; rejected or infeasible motions are not executed, and the reason is returned to the agent for replanning. The operator provides no task feedback and only approves, rejects, or stops motions.

\noindent \textbf{Safety statistics.}
Across 50 trials, the agent executes 951 direct-control motions. The safety check rejects 18 proposed trajectories: 13 for insufficient table clearance and five for exceeding joint velocity or acceleration limits. An additional 13 commands have no collision-free plan and are not executed, primarily in \emph{Store socks in drawer} (10) and \emph{Nest 3 cups} (3). No motions are rejected by the human operator. Following each rejection, the agent revises its command based on the planner feedback.

\subsection{Execution Efficiency}
\label{sec:supp-real-efficiency}

\Cref{tab:supp-real-cost} reports per-task execution efficiency. The 15 trials completed without direct control average 1.7 minutes and \$0.10, compared with 8.6 minutes and \$1.61 for the remaining 35 trials. Overall, episodes average 6.5 minutes and \$1.16, with agent inference accounting for the largest share of execution time. Three trials reach the 20-minute limit. On seen tasks, the agent invokes the VLA 1.3--2.5 times per trial, while the unseen task relies primarily on direct control, averaging 42.3 motions per episode. These results illustrate the complementary roles of learned motor skills and agentic control: the former provide efficient execution when applicable, while the latter extend the range of recoverable failures and feasible tasks. The controlled agent-only ablation in \cref{sec:supp-abl-agent-alone} further supports this complementarity.

\begin{table}[t]
\caption{\textbf{Real-world execution efficiency of \ourmodel.}
Mean episode duration, time breakdown (s), agent cost, and direct-control motions over 10 trials per task. Times exclude operator approval; the remaining $\approx$2\% is observation and bookkeeping.}
  \label{tab:supp-real-cost}
  \centering
  \footnotesize
  \setlength{\tabcolsep}{3pt}%
  \begin{tabular*}{\columnwidth}{@{\extracolsep{\fill}}lcccccc@{}}
    \toprule
    & \multicolumn{4}{c}{Time per episode (s)} & Cost & Direct Control \\
    \cmidrule(lr){2-5}
    Task & Total & Agent & VLA & Direct & (\$) & motions \\
    \midrule
    Place banana in box & 118 & 38 & 62 & 13 & 0.19 & 2.3 \\
    Sort 3 fruits & 324 & 104 & 101 & 114 & 0.72 & 19.2 \\
    Nest 3 cups & 321 & 174 & 79 & 61 & 0.98 & 11.8 \\
    Stack 3 cubes & 333 & 147 & 88 & 93 & 0.85 & 19.5 \\
    Store socks in drawer & 855 & 491 & 21 & 332 & 3.05 & 42.3 \\
    \midrule
    Seen tasks & 274 & 115 & 83 & 70 & 0.69 & 13.2 \\
    Overall & 390 & 190 & 70 & 122 & 1.16 & 19.0 \\
    \bottomrule
  \end{tabular*}
\end{table}

\subsection{Qualitative Results}
\label{sec:supp-real-qualitative}

\begin{figure*}[t]
  \centering
  \includegraphics[width=\linewidth]{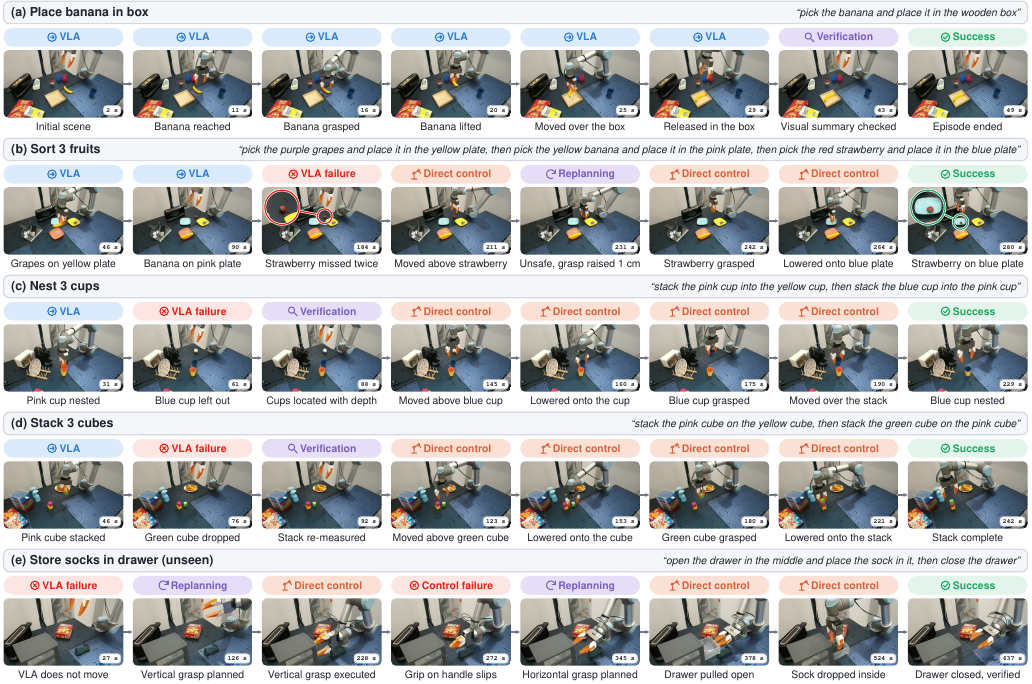}
    \caption{\textbf{Successful real-world manipulation examples.} Representative trajectories of \ourmodel across five tasks.
    (a) \emph{Place banana in box}: completed by the VLA alone.
    (b) \emph{Sort 3 fruits}: direct recovery after a failed VLA placement, with grasp adjustment.
    (c) \emph{Nest 3 cups}: depth-guided recovery after a failed grasp.
    (d) \emph{Stack 3 cubes}: recovery of a dropped cube through direct control.
    (e) \emph{Store socks in drawer}: successful execution of an unseen task through direct control, including grasp replanning after a slipped grasp.
    }
  \label{fig:supp-real}
\end{figure*}

\noindent \textbf{Successful trials.}
\Cref{fig:supp-real} illustrates successful executions across all five real-world tasks. Each frame shows the elapsed time in seconds, excluding operator approval.
\emph{Place banana in box} (trial 6): the VLA completes the task in a single call, and the agent verifies the result and ends the episode without direct control.
\emph{Sort 3 fruits} (trial 8): after the VLA places two fruits but repeatedly misses the strawberry, the agent takes direct control. The safety check rejects its first descent as too close to the table; the agent raises the grasp by 1\,cm and completes the placement.
\emph{Nest 3 cups} (trial 9): after the VLA nests the first cup but fails on the second, the agent identifies inconsistent depth measurements from one camera, cross-checks them against the other two, and completes the task.
\emph{Stack 3 cubes} (trial 9): the VLA drops the final cube beside the stack; the agent re-measures the stack and completes the placement through direct control.
\emph{Store socks in drawer} (trial 4): on this unseen task, the VLA makes no progress. The agent first grasps the handle with the fingers above and below it, loses the grip while pulling, and regrasps it with the fingers on either side; it then opens the drawer, places the sock, and closes the drawer.
Across these five trials, the one without direct control completes in 49\,s, whereas the four requiring direct control take 229--637\,s.

\begin{figure*}[t]
  \centering
  \includegraphics[width=\linewidth]{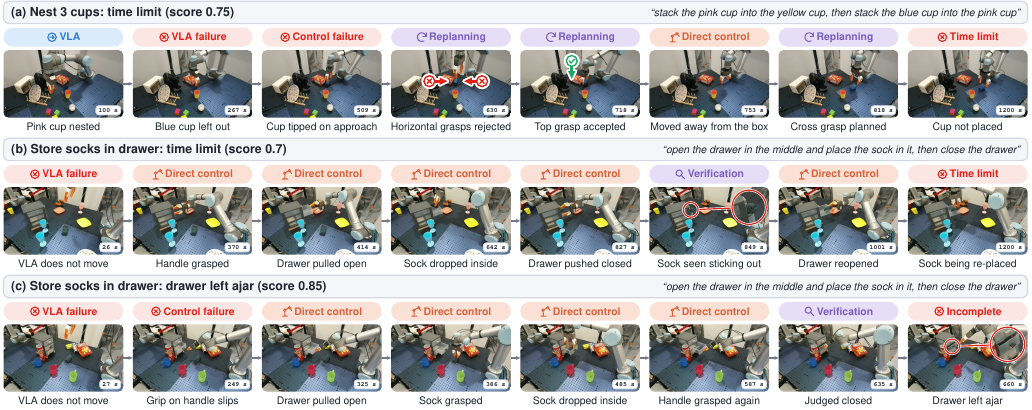}
    \caption{\textbf{Unsuccessful real-world manipulation examples.}
    (a) \emph{Nest 3 cups}: alternative grasp attempts after tipping the blue cup fail to complete the task before the time limit (score 0.75).
    (b) \emph{Store socks in drawer}: recovery from an incomplete sock placement reaches the time limit (score 0.70).
    (c) \emph{Store socks in drawer}: incorrect completion assessment leaves the drawer ajar (score 0.85).
    }
  \label{fig:supp-real-failures}
\end{figure*}

\noindent \textbf{Unsuccessful trials.}
\Cref{fig:supp-real-failures} illustrates three incomplete executions, highlighting recovery and completion-assessment limitations. Trials reaching the 20-minute limit end at 1200\,s.
\emph{Nest 3 cups} (trial 10): the agent tips the final cup during manipulation. Side grasps are rejected due to collision constraints, so the agent lifts the cup from above and moves it clear of a nearby box to regrasp it, but the episode reaches the time limit before the cup is nested (score 0.75).
\emph{Store socks in drawer} (trial 5): after placing the sock and closing the drawer, the agent detects that the sock protrudes, reopens the drawer, and attempts to reposition it, but reaches the time limit before completing the task (score 0.70).
\emph{Store socks in drawer} (trial 6): the agent places the sock and attempts to close the drawer, but incorrectly judges it closed. The drawer remains ajar, resulting in incomplete task execution (score 0.85).
The first two failures result from time limits during recovery, while the third reflects an incorrect completion assessment, consistent with the limitations identified by the oracle ablation (\cref{sec:supp-abl-oracle}).

\begin{figure*}[ht]
\centering
\fbox{\parbox{0.97\textwidth}{\scriptsize
Operate the $\langle$\emph{robot}$\rangle$ using only the registered tools. Start with an observation.

\smallskip
\textbf{Robot.} \emph{(Robot description, see \cref{tab:supp-embodiment}.)}

\smallskip
\textbf{Images and depth.} $\langle$\emph{Camera configuration.}$\rangle$ In the depth images darker is nearer, black is invalid, not a near surface, and the grey scale is the same in every frame (0.05 to 3 m); for metric values use query\_depth. Each image comes with its camera calibration, in the world frame of get\_proprio and move\_to, and a frame\_id: query\_depth reads them, so pass the frame\_id of the image you are looking at.

\smallskip
\textbf{Tools.} observe reads the cameras with depth and calibration, camera\_views reads them without, camera\_raw reads one at native resolution; get\_proprio reads the gripper pose, the fingers, the joints and the base; move\_to moves the gripper to a world-frame pose, set\_gripper opens or closes it, navigate\_to drives the base, stow\_arm parks the arm; query\_depth turns pixels of an image into world points and surfaces, check\_reach says whether a pose is within the arm's range; run\_policy hands one atomic action to the learned policy and check\_policy shows what it did; end\_episode ends the task. Each tool's description says what it takes and returns. There is no preview or camera-motion tool and no separate execute step: every tool acts immediately. Use native camera\_raw only when 224px images lack needed detail. Reuse useful observation views rather than repeatedly requesting every camera.

\smallskip
\textbf{Working the task.} Execute the task as a sequence of atomic actions. An atomic action consists of applying one skill to one object or fixture, such as $\langle$\emph{atomic-action examples}$\rangle$ (refer to the run\_policy description for examples). $\langle$\emph{Viewpoint conventions.}$\rangle$ Phrase each action using the exact words and names provided in the task instruction. If the entire task is a single atomic action, pass the instruction to the policy verbatim. Pass each action to run\_policy from the robot's current location and let the execution complete. Once it finishes, keep the robot stationary and judge from the state, using the execution report and check\_policy (if visual verification is needed), after every call, including retries: the action's effect is there on the right object (succeeded), the policy was still working towards it when the run stopped (progressing), or it is not there and the policy stopped or went wrong (failed). ``Still moving'' at the step cap says nothing by itself. After check\_policy, say in one sentence what the strip shows and your verdict before the next call. Look at what actually happens in the strip, as it may differ from what you expect: check that the policy acted on the object or part named in the instruction and that the result shows where it should. Never rerun an action whose effect is already there; if in doubt whether an action is complete, use other tools such as depth instead of rerunning the policy, which may undo it. To verify a state, find a view where the part is visible, read its position with query\_depth, and compare it with an observation taken before the action, by its frame\_id: $\langle$\emph{verification examples}$\rangle$; judge against the evaluation rules under Finishing. Succeeded: proceed by passing the next action to run\_policy. Progressing: call run\_policy again with the same instruction. Failed: retry up to twice; if the report says a joint is at its limit, stow the arm home before the retry, so the policy starts from the configuration it was trained from. If it still fails, assume direct control to complete the action using the other tools, then hand the next action back to run\_policy. Move the arm or the base only when you have assumed direct control, including stowing operations. While in direct control, ensure every coordinate sent to move\_to or navigate\_to originates directly from a tool (such as a point from query\_depth or a pose from get\_proprio); never estimate coordinates visually. Inspect feedback continuously and adjust as needed. Stow the arm clear whenever it obstructs required visual feedback.

\smallskip
\textbf{Finishing.} The grade is the benchmark's own success check for the task, evaluated during the episode: the task counts as done the first time its conditions hold. $\langle$\emph{Benchmark guidance.}$\rangle$ Each action's conditions are verified when it completes, as described under Working the task, and need no second look. When the last action's effect is verified, release, withdraw the hand, and take one observation to confirm that nothing was disturbed and the clearances hold. End with end\_episode when finished. Stop on EPISODE OVER; no grading feedback is available.
}}
\caption{\textbf{Shared system-level instructions}, appended to the default system prompt. Text in $\langle$angle brackets$\rangle$ is instantiated for each benchmark and embodiment.}
\label{fig:supp-guide-robocasa}
\end{figure*}

\section{Limitations}
\label{sec:supp-limitations}

While \ourmodel demonstrates the benefits of combining learned motor skills with agentic reasoning, several challenges remain. Although our framework substantially reduces inference overhead compared with agent-only execution, its efficiency remains insufficient for many practical applications, with agent inference latency and cost constituting the main bottlenecks. The effectiveness of our approach also depends on the complementary capabilities of the underlying VLA and agent. Improvements in learned manipulation skills and more efficient reasoning models could therefore directly benefit our framework without requiring changes to its overall design. Operating exclusively on robot-accessible information introduces challenges in execution assessment, as partial observability can lead to uncertainty about task completion. Similarly, inaccurate depth measurements and spatial grounding errors can limit the precision of direct control. Although our recovery mechanisms improve robustness to policy failures, certain physical states remain irrecoverable within the robot's capabilities, such as when objects fall outside its reachable workspace. Finally, while our real-world experiments demonstrate the effectiveness of agent-driven intervention on a physical robot, direct-control motions currently require human approval as an additional safety precaution. More efficient reasoning, richer spatial representations, and stronger autonomous safety mechanisms are promising directions toward practical deployment.

\begin{figure*}[p]
\centering
\fbox{\parbox{0.97\textwidth}{\scriptsize
\textbf{\texttt{run\_policy}.} Hand the robot to a learned manipulation policy for one atomic action. Without \texttt{steps} it runs until no motion for 32 steps or at most 448 steps; \texttt{steps} caps the run (multiple of 16, 16 to 448, 20 steps per second). \texttt{instruction} is one atomic action of the task, a single skill on a single object, phrased like these: ``open the right drawer'', ``turn on the sink faucet'', ``press the start button on the microwave'', ``pick the mug from the counter and place it in the cabinet'', ``navigate to the sink''. A pick and its place are one action: never only the pick or only the place. The policy sees the robot's cameras and state and controls the arm and gripper, and the base. It does not know when the action is complete and never reports success. Returns the steps run, what stopped the run, what the fingers did during the run (closed on something or on nothing, opened, the object slipped out), the same readout as get\_proprio, and RGB views of the three cameras. If the policy was moving the gripper when the run stopped, the fingers finish before the report. Call it again to continue, or with another instruction to switch.

\smallskip
\textbf{\texttt{check\_policy}.} Show what the last run\_policy call did, as the policy saw it: one image whose columns are moments of the call in time order (its first and last steps, the steps of any gripper events during the call, the others evenly spaced in between), each labelled with its step and event, and whose rows are the agentview, agentview\_right and wrist cameras. \texttt{columns} (6 to 12, default 8) sets how many moments are shown: more for a short or subtle action such as a press. No movement. The last column is the scene at the end of the call.

\smallskip
\textbf{\texttt{query\_depth}.} Read 3D geometry from a view's depth map, in the world frame used by move\_to, navigate\_to and get\_proprio. Coordinates are in the 224x224 image (u right, v down); pixels read off a camera\_raw image (448x448) must be halved. Pixel form (u, v): the 3D point there and its depth, median over 5x5, invalid where the depth image is black. Box form [u0, v0, u1, v1], cells 8 or 16: a depth grid and a height grid over the box, plus a summary of the nearest layer (split from what is behind at the nearest depth gap of 3 cm or more): its share of the points, depth, 3D centre, its centre relative to the fingertips (ahead or behind, left or right, above or below as in the wrist image), world extent and best-fit plane with its residual, and what lies behind. The box form gives a surface's orientation, an object's size or edges, or several points at once; the pixel form, one exact point. It reads the native depth, not the 8-bit image, so it resolves millimetres. A small depth gap at the split means the nearest-layer summary is uncertain. A plane residual of centimetres, flagged ``not one surface'', means the box covers more than one surface or a protruding part such as a handle: draw a tighter box, or follow up with the pixel form. Before closing the fingers, read the placement relative to the fingertips from the summary rather than combining points and poses by hand. frame\_id selects the snapshot, one of the last 8 (default the current one): pass the frame\_id written with the image being read; the point comes from that snapshot's depth and camera pose, so it stays valid after the robot has moved, as long as the scene has not changed. Typical use: a box to read a surface, an edge or an object's size and facing in one call, then the pixel that becomes the move\_to target, checking that the returned depth matches what the image suggests. No movement, no image.

\smallskip
\textbf{\texttt{move\_to}.} Move the gripper to an absolute target in the world frame that get\_proprio reports: x, y, z in metres (fingertip midpoint, +z up) and roll, pitch, yaw in degrees as get\_proprio's rpy\_deg. Any argument left out keeps its current value, so one argument moves along one axis; with none, nothing happens. One waypoint: the controller interpolates and stops short when blocked. Returns how the move ended (reached; contact at the hand or on the arm; joints at their limit; no progress), whether a held object slipped out, RGB images of the three cameras, the actual pose, the position change and the remaining target error. The fingers keep their state: open or close them with set\_gripper. If the move fell short, look before retrying: the same move again usually stops in the same place, and with a joint at its limit it certainly will; stow\_arm home unwinds the arm, then approach again.
}}
\caption{\textbf{Tool descriptions} of \texttt{run\_policy}, \texttt{check\_policy}, \texttt{query\_depth}, and \texttt{move\_to} on RoboCasa365, as given to the agent.}

\label{fig:supp-tooldefs}
\end{figure*}

\begin{figure*}[p]
\centering
\fbox{\parbox{0.97\textwidth}{\scriptsize
\textbf{Task prompt.} Control the simulated robot arm to complete the following task.

Task: $\langle$\emph{task instruction}$\rangle$

The interface guide in your system prompt describes the tools.

The benchmark checks the task's conditions during the episode. When you believe the task is complete, call end\_episode. That call is final: there is no second attempt, and you get no feedback before it, so check the scene yourself first. Fumbling is not failing: you may retry the task as often as you like within the turn and time budget. What you cannot retry is the declaration.

Before each tool call, say in one or two sentences what you are about to do and why: what you believe the scene looks like, what the last result told you, what this action is meant to achieve, and whether what it needs is already in place. Afterward, briefly state all visible changes, expected or not. If something did not work, say what you think went wrong before trying again.

Act fully autonomously; do not ask questions.

\medskip\hrule\medskip
\textbf{Context-compaction instructions.} This conversation drives a simulated mobile manipulator (an arm on a mobile base) through tool calls that return camera images. The summary replaces all earlier images and tool results; only the last turn survives verbatim, so the summary is the only record of everything seen before it. Alongside the sections above, carry these forward concretely, with numbers, not prose:

1. Scene state now: for every object and fixture that matters, where it currently is (world coordinates when you have them from query\_depth or get\_proprio, with the extents and plane normals you measured, otherwise its position relative to a named landmark or another object). Note any object that has been moved from where it started, any that is in a pose the task did not intend (tipped, dropped, out of reach), and the state of articulated or switchable parts you changed (door open or closed, drawer position, knob turned, button pressed and how many times).

2. Robot state now: base position and yaw, gripper position and roll/pitch/yaw, the measured finger width, joints at their limit if any, whether the arm is stowed (home or clear) or was last moved by you or the policy, and whether the gripper is holding something and what.

3. Progress against the task: the atomic actions planned, in order, each with its status (succeeded, in progress, failed), how many run\_policy attempts the current one has used, whether it is under direct control, and what the next call is.

4. What has already failed, and the diagnosis. Grasps that slipped or closed on nothing, placements that missed or knocked something over, moves that stopped short and where, run\_policy instructions that stalled or did the wrong thing (the exact phrasing and the steps run), and explanations you have already ruled out. For each, say what you concluded caused it, so the approach is not repeated verbatim. This is the most valuable thing to preserve and the easiest to lose.

5. Calibration learned by doing: approach heights and descent depths that worked, the roll/pitch/yaw that aligned the jaws, base poses that put a target within reach, cameras that made a region legible. State them as usable numbers.

Be specific enough that the next turn can act without another look around: ``mug at (3.12, $-$0.31, 0.93), bowl staged left of it, base at (2.60, $-$0.40) yaw 90, gripper open and empty 8 cm above the mug; the first grasp at z=0.83 closed on air, 0.79 held'', not ``made progress on the objects''.

After compaction, before taking another physical action, observe the scene and read the robot state. Reconcile both with the summary; when they disagree, trust the fresh observations and revise the plan before moving the robot.
}}
\caption{\textbf{Task prompt and context-compaction instructions} on RoboCasa365. The task prompt is the first user message; only the task instruction changes between episodes. On RoboVoLo and on the real robot, the context-compaction instructions drop the clauses about the mobile base and name the corresponding robot.}
\label{fig:supp-task-compaction}
\end{figure*}

\end{document}